\documentclass[10pt,twocolumn,letterpaper]{article}

\usepackage[OT1]{fontenc}

\usepackage[pagenumbers]{cvpr} %

\usepackage{colortbl}
\usepackage{multirow}
\usepackage{nicematrix}

\newcommand{\ours}{\mbox{\textit{ReViSD}}}

\ifdefined\pdfsuppressptexinfo\pdfsuppressptexinfo=-1\fi

\newif\ifpapersupplement
\papersupplementtrue

\ifpapersupplement
    \usepackage{titletoc}
\fi

\usepackage{algorithm}
\usepackage{algpseudocode}
\usepackage{wrapfig}
\renewcommand{\ours}{\mbox{\textit{SP-ViSD}}}
\AtBeginDocument{%
  \crefname{algorithm}{Algo.}{Algos.}\Crefname{algorithm}{Algo.}{Algos.}%
  \Crefname{figure}{Fig.}{Figs.}\Crefname{table}{Tab.}{Tabs.}%
  \Crefname{section}{Sec.}{Secs.}\Crefname{equation}{Eq.}{Eqs.}%
  \crefname{appendix}{App.}{Apps.}\Crefname{appendix}{App.}{Apps.}%
  \crefname{subappendix}{App.}{Apps.}\Crefname{subappendix}{App.}{Apps.}}
\newcommand{\csdsd}{\texorpdfstring{\mbox{C(SD)\textsuperscript{2}}}{C(SD)2}}

\newif\ifrevision
\revisionfalse
\definecolor{revblue}{RGB}{0,70,200}
\definecolor{refgreen}{RGB}{0,140,60}
\definecolor{pendorange}{RGB}{205,90,0}

\newcommand{\rev}[1]{\ifrevision{\color{revblue}#1}\else#1\fi}

\usepackage[normalem]{ulem}
\newif\ifreviewmarks
\reviewmarkstrue

\definecolor{cvprblue}{rgb}{0.21,0.49,0.74}
\usepackage[pagebackref,breaklinks,colorlinks,allcolors=cvprblue]{hyperref}

\def\confName{CVPR}
\def\confYear{2027}

\title{SP-ViSD: Student-Paced Visual Curriculum for Self-Distillation of Vision-Language Models}

\author{
HyungRok Jung$^{1*}$\qquad Ayeong Cho$^{1*}$\qquad Jeany Son$^{2}$\qquad Kwanyoung Kim$^{1\dagger}$\\[0.4em]
$^{1}$Department of AI, GIST\\
$^{2}$Graduate School of Artificial Intelligence, POSTECH\\[0.2em]
{\tt\small \{jhrock2001, ayeongcho\}@gm.gist.ac.kr,\quad jeany@postech.ac.kr,\quad k0.kim@gist.ac.kr}
}

\begin{document}
\maketitle
\renewcommand{\thefootnote}{\fnsymbol{footnote}}
\footnotetext[1]{Equal contribution.}
\footnotetext[2]{Corresponding author.}
\renewcommand{\thefootnote}{\arabic{footnote}}
\begin{abstract}
On-policy self-distillation (OPSD) \rev{enables vision-language models to improve without external teachers or rewards, providing} dense token-level supervision \rev{on their own responses}.
\rev{However, it} requires \rev{an} informative asymmetry between a self-teacher and a student with shared parameters, \rev{which} visual OPSD commonly obtains from \rev{\emph{privileged information}, an input given only to the self-teacher such as crops of} annotated evidence regions.
\rev{When} only image--question pairs are given, existing methods \rev{instead} rely on fixed or stochastic views \rev{set before training, which follow neither the evidence nor the evolving student}.
\rev{Interestingly, o}ur analysis shows that the response attention of the student already localizes such evidence without region-level supervision.
\rev{Building on this finding, we} propose Student-Paced Visual Curriculum for Self-Distillation (\ours{}), which \rev{lets} the evolving student \rev{design its own visual curriculum:} a negative reference view \rev{starts fully masked and} reveals the least-attended regions first at a pace set by student feedback.
\rev{Since this target differs from the student only on a few candidates that softmax-based divergences barely register, we further propose} \csdsd{}\rev{, which reweights} Concrete Score Distillation \rev{toward the candidates whose prediction changes under the mask}.
Across Qwen3-VL and Qwen3.5 at 2B and 4B scales, \ours{} improves every base model and outperforms \rev{evidence-agnostic} visual OPSD methods on average in most settings.

\end{abstract}

\section{Introduction}
\label{sec:intro}
\begin{figure}[t]
    \centering
    \begin{subfigure}[t]{\linewidth}
        \centering
        \includegraphics[width=0.97\linewidth,height=0.20\textheight,keepaspectratio]{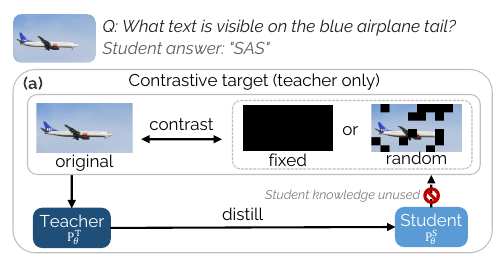}
        \phantomsubcaption
        \label{fig:motivation:a}
    \end{subfigure}
    \par\smallskip
    \begin{subfigure}[t]{1\linewidth}
        \centering
        \includegraphics[width=0.97\linewidth,height=0.20\textheight,keepaspectratio]{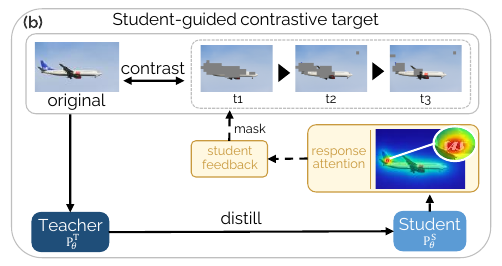}
        \phantomsubcaption
        \label{fig:motivation:b}
    \end{subfigure}
    \caption{\textbf{Visual guidance for on-policy self-distillation.}
    \rev{(a) Existing visual OPSD fixes the visual condition before training, such as a blank reference or a perturbed student input~\cite{vcsd2026,s2vopd2026}.
    (b) \ours{} masks the regions the student attends to most and reveals the rest at a pace set by student feedback.}}
    \label{fig:motivation}
    \vspace{-2em}
\end{figure}

Post-training through supervised fine-tuning (SFT), reinforcement learning, and distillation has become a key stage for improving large language models (LLMs) and large vision-language models (LVLMs)~\cite{bai2025qwen3vl,qwen2026qwen35}.
\rev{SFT imitates curated responses}~\cite{wei2022flan,ouyang2022instructgpt,wang2023selfinstruct,zhou2023lima}\rev{, whose distribution differs from what the model generates, and} group relative policy optimization (GRPO)~\cite{shao2024deepseekmath,guo2025deepseekr1,yu2025dapo,liu2025drgrpo} \rev{learns from a single outcome reward per response.}
\rev{On-policy distillation (OPD) addresses both by supervising every token of student-generated responses with a teacher, and} has proven effective for LLMs~\cite{gu2024minillm,agarwal2024gkd,ko2024distillm,ko2025distillm2,yang2025qwen3,xing2026tropd} and LVLMs~\cite{bousselham2026vold,yoon2026decomposed,liu2026vaopd,yin2026hopd,xue2026fpopd,feng2026vcopd}.

Conventional OPD \rev{obtains the \emph{teacher--student asymmetry} that turns teacher knowledge into informative supervision} from the capability gap between an external teacher and the student~\cite{gu2024minillm,agarwal2024gkd,xing2026tropd,niu2026tokenizer,he2026simpleopd}\rev{, which requires a stronger model during training.}
\rev{O}n-policy self-distillation (OPSD) \rev{removes this requirement by assigning} both roles to the same model~\cite{zhao2026opsd}\rev{, so the self-teacher can be more informative than the student only through \emph{privileged information}, an input given to the teacher alone.}
LLM self-distillation \rev{gives} the self-teacher reference \rev{solutions or} reasoning traces as privileged \rev{information}~\cite{zhao2026opsd,shen2026purified,tian2026privilegedcontext,chen2026bsd,saadi2026mcpd}.

For LVLMs, \rev{the privileged information is visual:} representative methods \rev{give the self-teacher} crops of annotated evidence regions~\cite{visionopd2026,pvd2026,chen2026basopd,vad2026,ead2026,opdv2026}.
However, \rev{locating such evidence} requires region-level annotations or auxiliary models~\cite{visionopd2026,venkatraman2026cvpd}.
\rev{Without them,} evidence-agnostic methods derive the asymmetry \rev{from image--question pairs alone}~\cite{s2vopd2026,vcsd2026}, either contrasting predictions on the original and \rev{fully masked} images~\cite{vcsd2026} or degrading the student input~\cite{wang2026nopd,s2vopd2026,zhu2026rpopsd,jeddi2026scopd}.

In both cases, the visual condition follows a rule fixed before training rather than depending on the current student (\cref{fig:motivation:a})\rev{, so it neither locates the evidence on which the student relies nor follows the student as it evolves}.
We therefore ask: \textbf{\textit{\rev{since the student is the one who learns, can it design its own curriculum by deciding what its self-teacher masks and when to reveal it?}}}

\rev{To answer this question, we first find that the response attention of the student already localizes the relevant evidence without region-level supervision (\cref{sec:motivation}).}
\rev{Building on this finding,} we introduce \emph{\textbf{S}tudent-\textbf{P}aced \textbf{Vi}sual Curriculum for \textbf{S}elf-\textbf{D}istillation} (\ours{}), which lets the evolving student \rev{design its own curriculum:} which image regions \rev{its self-teacher masks} and how fast these regions are revealed.
\ours{} \rev{masks the most attended regions in a negative reference view.}
\rev{Contrasting this view with the original image} yields a self-teacher target that emphasizes \rev{the} evidence on which the student relies.
\rev{The view starts fully masked and reveals} the least-attended regions first, \rev{and a feedback controller sets this pace by} how strongly the \rev{masked} regions still change the prediction.

Since the self-teacher shares parameters with the student, the resulting target departs from the student prediction only \rev{on a few candidates}.
\rev{Existing OPD and OPSD methods measure this difference with forward KL, reverse KL, or their mixtures, which compare softmax-normalized distributions and barely register small changes among unlikely candidates.}
\rev{Concrete Score Distillation (CSD)~\cite{kim2026csd} addresses this by matching} \rev{log-probability ratios over candidate pairs} with freely chosen pair weights, \rev{yet its default weights still follow reverse KL (\cref{sec:supp_csd_reverse_kl}).}
\rev{Building on CSD, we propose Concrete Score Distillation for Self-Distillation (\csdsd{}), which shifts these weights toward candidates whose probability changes under the mask, so that the student also decides what the loss emphasizes.}

Our contributions are summarized as follows:
\begin{itemize}
    \item We propose \ours{}, \rev{in which the student decides which regions the reference view of its self-teacher masks, how fast they are revealed, and, through} \csdsd{}, \rev{which candidates the loss emphasizes}.
    \item We show that the response attention of the student localizes the evidence that drives the prediction even without region-level supervision, which provides a training-free signal for constructing visual conditions.
    \item Across Qwen3-VL and Qwen3.5 at 2B and 4B scales, \ours{} improves every base model and achieves the highest ten-benchmark average among evidence-agnostic visual OPSD methods in three of four settings.
\end{itemize}

\section{Background}
\label{sec:background}
\label{sec:related_work}
\label{sec:preliminaries}
\begin{figure*}[t]
    \centering
    \begin{subfigure}[b]{0.33\textwidth}
        \centering
        \includegraphics[width=\linewidth]{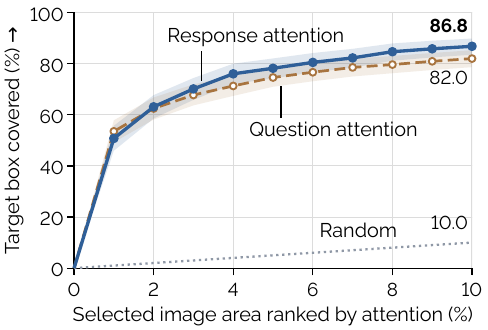}
        \caption{Target-box localization}
        \label{fig:attention_localization:a}
    \end{subfigure}
    \hfil
      \begin{subfigure}[b]{0.285\linewidth}
    \centering
    \includegraphics[width=\linewidth]{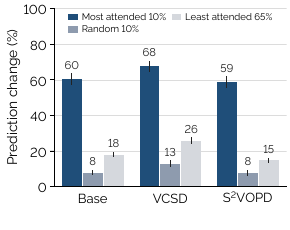}\par\nointerlineskip
    \hfill\begin{minipage}[b]{\dimexpr\linewidth-18pt\relax}
    \caption{Effect of hiding image regions}
    \label{fig:attention_localization:b}
    \end{minipage}
  \end{subfigure}
  \hfill
  \begin{subfigure}[b]{0.335\linewidth}
    \centering
    \includegraphics[width=\linewidth]{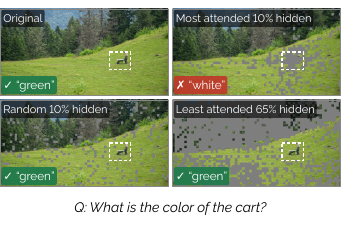}
    \caption{Answers under each masked view}
    \label{fig:attention_localization:c}
  \end{subfigure}
    \caption{\textbf{Response attention locates the evidence that drives the prediction.}
    (a) Target-box coverage\rev{, the fraction of the annotated target box inside the selected area,} by the image area ranked by response or question attention (Qwen3.5-4B, 191 V$^*$ questions).
    (b) Prediction change of Qwen3-VL-4B before (Base) and after VCSD or S$^2$VOPD training when the most-attended 10\%, a random 10\%, or the least-attended 65\% of visual tokens are grayed out, as Jensen--Shannon divergence relative to the \rev{fully masked image}.
    (c) Base-model answers under each masked view, with the target in the dashed box.
    Bands and error bars are 95\% bootstrap intervals over questions.}
    \label{fig:attention_localization}
    \vspace{-1em}
\end{figure*}

\subsection{On-Policy Self-Distillation}
\label{sec:background_opsd}

On-policy distillation (OPD) trains a student $\pi_\theta$ to match a teacher $\pi_\phi$ along student-generated trajectories~\cite{agarwal2024gkd}.
For an image--question pair $(I,x)\sim\mathcal D$, the student samples a response $y=(y_1,\ldots,y_L)$, and at each position $t$ with prefix $y_{<t}$, OPD matches the student distribution $\mathbf p_{\theta,t}^S=\pi_\theta(\cdot\mid \rev{c^S},y_{<t})$ to the teacher distribution $\mathbf p_{\phi,t}^T=\pi_\phi(\cdot\mid \rev{c^T},y_{<t})$\rev{, where both input conditions are $c^S=c^T=(I,x)$,} under a discrepancy $D(\mathbf q\|\mathbf p)$ of the student $\mathbf p$ from the target $\mathbf q$:
\begin{equation}
    \mathcal L_{\mathrm{OPD}}(\theta)
    =
    \mathbb E_{\begin{subarray}{l}
        (I,x)\sim\mathcal D\\
        y\sim\pi_{\theta}(\cdot\mid I,x)
    \end{subarray}}
    \!\left[
        \frac{1}{L}\sum_{t=1}^{L}
        D\bigl(\mathbf p_{\phi,t}^T\,\|\,\mathbf p_{\theta,t}^S\bigr)
    \right].
    \label{eq:background_opd_objective}
\end{equation}
\rev{Existing OPD and OPSD methods instantiate $D$ as forward KL~\cite{vcsd2026}, reverse KL~\cite{gu2024minillm}, or the generalized Jensen--Shannon divergence~\cite{agarwal2024gkd,zhao2026opsd,visionopd2026,s2vopd2026}, and this choice fixes how candidate tokens are weighted in the loss.}
On-policy self-distillation (OPSD) instead derives the teacher from the same model and forms the asymmetry through additional context or modified inputs and targets~\cite{zhao2026opsd,s2vopd2026,vcsd2026}.
With teacher parameters $\widetilde\theta$ \rev{taken from the student without gradients, either the current parameters~\cite{zhao2026opsd} or their exponential moving average~\cite{vcsd2026}}, the detached target $\mathbf p_{\widetilde\theta,t}^T=\pi_{\widetilde\theta}(\cdot\mid \rev{c^T},y_{<t})$ replaces the teacher distribution in \cref{eq:background_opd_objective}\rev{, and $c^T$ differs from $c^S$ in one of the three ways of \cref{sec:related_visual_opsd}}:
\begin{equation}
    \mathcal L_{\mathrm{OPSD}}(\theta)
    =
    \mathbb E_{\begin{subarray}{l}
        (I,x)\sim\mathcal D\\
        y\sim\pi_{\theta}(\cdot\mid I,x)
    \end{subarray}}
    \!\left[
        \frac{1}{L}\sum_{t=1}^{L}
        D\bigl(\mathbf p_{\widetilde\theta,t}^T\,\|\,\mathbf p_{\theta,t}^S\bigr)
    \right].
    \label{eq:prelim_opsd_objective}
\end{equation}
\rev{Since the self-teacher shares parameters with the student, \cref{eq:prelim_opsd_objective} supervises the student only when $c^T$ and $c^S$ differ, so OPSD depends on how this asymmetry is formed.}

\subsection{Teacher\rev{--}Student Asymmetry}
\label{sec:related_visual_opsd}

Since OPSD derives the teacher and student from the same model, constructing an informative teacher--student asymmetry is a key challenge for self-distillation.
\rev{Existing methods condition two predictions on different visual inputs and measure the asymmetry by the per-candidate log-probability gap $\mathbf d_t\in\mathbb R^{|\mathcal V|}$, with superscripts denoting the input condition, in one of three forms:}
\begin{align}
    \mathbf d_t^{\mathrm{ctx}}
    &=
    \log\mathbf p_{\widetilde\theta,t}^{(I,\mathcal C)}
    -
    \log\mathbf p_{\theta,t}^{I},
    \label{eq:background_asymmetry_privileged}\\
    \mathbf d_t^{\mathrm{lo}}
    &=
    \log\mathbf p_{\widetilde\theta,t}^{I}
    -
    \log\mathbf p_{\theta,t}^{I^{\mathrm{lo}}},
    \label{eq:background_asymmetry_restricted}\\
    \mathbf d_t^{-}
    &=
    \log\mathbf p_{\widetilde\theta,t}^{I}
    -
    \log\mathbf p_{\widetilde\theta,t}^{I^{-}}.
    \label{eq:background_asymmetry_predictive_contrast}
\end{align}

\noindent\rev{\textbf{Privileged context.} The self-teacher receives privileged information $\mathcal C$ (\cref{eq:background_asymmetry_privileged}), such as} evidence-centered crops of labeled regions~\cite{visionopd2026,pvd2026,chen2026basopd}, intermediate images from visual reasoning~\cite{li2026visualopsd}, or scene descriptions~\cite{sick2026opst}\rev{, and \cref{eq:prelim_opsd_objective} reduces this gap}.

\noindent\rev{\textbf{Restricted student input.} The self-teacher keeps the original image (\cref{eq:background_asymmetry_restricted}),} whereas the student receives corrupted, augmented, or lower-resolution images~\cite{wang2026nopd,s2vopd2026,zhu2026rpopsd} or fewer visual tokens~\cite{li2026ltopd,jeddi2026scopd} and also samples the response under this restricted observation~\rev{$I^{\mathrm{lo}}$, and \cref{eq:prelim_opsd_objective} reduces this gap}.

\noindent\rev{\textbf{Contrastive target.} Two self-teacher predictions are compared (\cref{eq:background_asymmetry_predictive_contrast}), under} the original image $I$ and a reference image $I^{-}$ \rev{in which the evidence is erased or degraded, such as a blank or perturbed image}.
\rev{Unlike the other two gaps, $\mathbf d_t^{-}$ reshapes the target distribution, \eg, $\mathbf q\propto\mathbf p_{\widetilde\theta,t}^{I}\odot\exp(\alpha\mathbf d_t^{-})$~\cite{vcsd2026}, which \cref{eq:prelim_opsd_objective} then distills.}
\rev{Region-supervised methods use such a contrast to refine the supervision of a privileged teacher~\cite{vad2026,wang2026cvopd,opdv2026,ead2026}, whereas evidence-agnostic methods build the target against a fully masked image~\cite{vcsd2026} or use the contrast to select response positions or regions~\cite{jeddi2026scopd,venkatraman2026cvpd}.}

In all three forms, the visual condition is set by labels or fixed rules rather than by the current student.
\rev{\ours{} builds on the contrastive target but lets the student choose the reference view and the pace at which it changes (\cref{sec:method}), and} \cref{sec:supp_related_work} reviews further related work.

\subsection{Concrete Score Distillation}
\label{sec:background_training}

\rev{As discussed in \cref{sec:background_opsd}, existing methods instantiate $D$ as} forward KL, reverse KL, or \rev{the} Jensen--Shannon divergence\rev{, which} compare softmax-normalized distributions, and their gradients scale with token probabilities.
Because softmax exponentiates and normalizes the logits, discrepancies among low-probability candidates map to nearly indistinguishable probabilities and thus yield weak learning signals for these candidates.

Concrete Score Distillation (CSD) addresses this issue with a logit-level objective based on discrete score matching~\cite{kim2026csd}.
At each position $t$, CSD compares the teacher and student log-probability ratios over all pairs of candidate tokens $u,v$ in the vocabulary $\mathcal V$.
For a given pair $(u,v)$, the two log ratios differ by $[\mathbf r_t]_u-[\mathbf r_t]_v$, where $\mathbf r_t=\log\mathbf p_{\phi,t}^{T}-\log\mathbf p_{\theta,t}^{S}$ is the teacher--student log-probability residual, and weighting functions $\omega_1$ and $\omega_2$ over $\mathcal V$ give the factorized CSD objective \rev{as follows}:
\begin{equation}
    \mathcal L_{\mathrm{CSD},t}(\theta)
    = \frac{1}{2}\sum_{u,v\in\mathcal V}
      \omega_1(u)\omega_2(v)
      \bigl([\mathbf r_t]_u-[\mathbf r_t]_v\bigr)^2.
    \label{eq:prelim_csd}
\end{equation}

Since the softmax normalizer cancels in each log ratio, CSD depends only on relative preferences between candidates, and the factorized weights reduce the cost to $O(|\mathcal V|)$ per position while leaving $\omega_1$ and $\omega_2$ free to choose.
\rev{The choice of weights alone thus changes which candidate pairs the loss emphasizes, and CSD~\cite{kim2026csd} uses student, teacher, or uniform weights and their interpolation.}
With both weights set to the detached student distribution, however, the CSD gradient at the current student is proportional to the reverse-KL gradient (\cref{sec:supp_csd_reverse_kl}), so any benefit of CSD comes from departing from these weights.

\section{Motivation}
\label{sec:motivation}
\begin{figure*}[t]
    \centering
    \includegraphics[width=\textwidth]{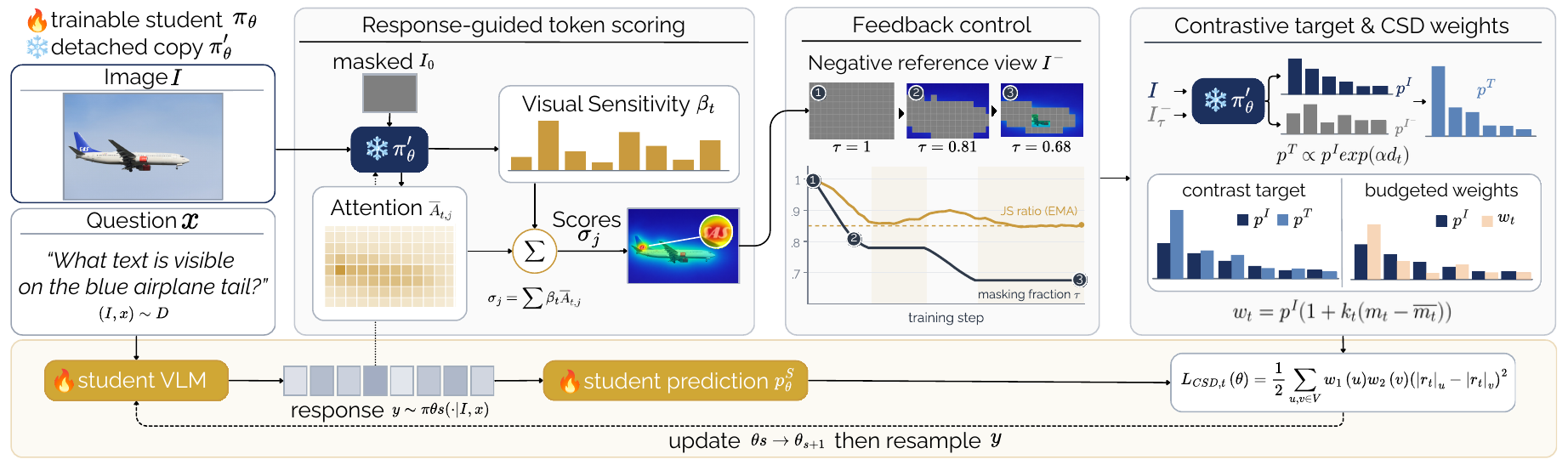}
    \caption{\textbf{Overview of \ours{}.}
    \rev{From its sampled response, the student scores the visual tokens and masks the highest-scoring fraction $\tau$ to form the negative reference view $I_\tau^-$, and a feedback controller adjusts $\tau$ during training.
    The contrast between $I$ and $I_\tau^-$ defines the target, which \csdsd{} distills with budgeted weights.}
    All values are illustrative.}
    \label{fig:framework}
\end{figure*}

\rev{We analyze the two questions behind a student-designed curriculum: whether the student knows where the evidence for its answer lies, which decides where to mask} (\cref{sec:motivation_attention}), and \rev{how much to mask, which we derive by decomposing the contrast against the fully masked image $I^0$} (\cref{sec:motivation_budget}).

\subsection{Evidence Cues in Response Attention}
\label{sec:motivation_attention}

\rev{Prior work shows that the attention of LVLMs points to question-relevant regions, which can be used to crop images at inference~\cite{zhang2025mllmsknow}.}
\rev{Inspired by this, we measure where the attention from the response of the student, which follows its own answer, points.}
\rev{Interestingly, on Qwen3.5-4B~\cite{qwen2026qwen35}, the 10\% of the image that this attention ranks highest contains 86.8\% of the annotated target box on the 191 questions of V$^*$~\cite{wu2024vstar} and 56.9\% on the 845 questions of ZoomBench~\cite{wei2026zwz}, whereas a random 10\% contains only 10.0\% (\cref{fig:attention_localization:a}).}
\rev{This is as accurate as the attention from the question used in~\cite{zhang2025mllmsknow}, which means that the student already looks at the evidence for its answer without region labels.}

\rev{We next examine how large the effect of masking these regions is.}
\rev{Following perturbation-based attribution and its evaluation~\cite{samek2017evaluating,fong2017meaningful,petsiuk2018rise}, we gray out visual tokens of Qwen3-VL-4B~\cite{bai2025qwen3vl} on each V$^*$ response and measure the change of the next-token distribution by the Jensen--Shannon divergence~\cite{lin1991divergence}, relative to the change under the fully masked image $I^0$.}
\rev{Masking only the 10\% most-attended tokens reproduces 60\% of the effect of $I^0$, whereas a random 10\% or even the least-attended 65\% reproduces only 8\% or 18\% (\cref{fig:attention_localization:b}).}
\rev{\Cref{fig:attention_localization:c} shows the same qualitatively: masking the most-attended 10\%, which covers the cart, changes the answer from ``green'' to ``white'', whereas the other two masks keep it.}
\rev{The same holds for the students trained by VCSD and S$^2$VOPD, so the regions that the student attends to most are the evidence on which its prediction depends~\cite{jain2019attention}.}
\rev{Masking these regions therefore gives the largest effect, and since even the least-attended 65\% carries only 18\% of the effect, the least-attended regions can be revealed first while the most-attended ones stay masked.}

\subsection{Contrast Decomposition under a KL \rev{Bound}}
\label{sec:motivation_budget}
\rev{\cref{sec:motivation_attention} shows where to mask, and we now analyze how much to mask.}
\rev{Let $I_\tau^-$ denote the negative reference view in which the fraction $\tau\in[0,1]$ of image regions that the response attends to most is masked.}
\rev{With $\tau=1$ the whole image is masked ($I_1^-=I^0$), with $\tau=0$ nothing is masked ($I_0^-=I$), and lowering $\tau$ reveals the least-attended regions first.}
\rev{Existing methods contrast $I$ with $I^0$~\cite{vcsd2026}, and placing $I_\tau^-$ between the two decomposes this contrast $\mathbf d^{0}$ exactly into two terms:}
\begin{equation}
    \mathbf d^{0}
    =
    \underbrace{\log\mathbf p^{I}-\log\mathbf p^{I_\tau^-}}_{\text{evidence term }\mathbf d(\tau)}
    +
    \underbrace{\log\mathbf p^{I_\tau^-}-\log\mathbf p^{I^0}}_{\text{context term }\mathbf c(\tau)}.
    \label{eq:motivation_decomposition}
\end{equation}
\rev{The evidence term is the change caused by masking the most-attended regions, and the context term is the further change caused by masking the rest of the image.}

\rev{This decomposition shows why contrasting with the whole image is inefficient.}
\rev{The contrastive target of \cref{sec:related_visual_opsd} tilts the self-teacher prediction $\mathbf p=\mathbf p^{I}$ by a contrast $\mathbf d$ and is kept close to $\mathbf p$ by a KL bound $\zeta$, which limits $\alpha$:}
\begin{equation}
    \mathbf q\propto\mathbf p\odot\exp(\alpha\mathbf d),
    \qquad
    D_{\mathrm{KL}}(\mathbf q\|\mathbf p)\le\zeta.
    \label{eq:motivation_budget_target}
\end{equation}
\rev{The target can thus move only a limited distance from $\mathbf p$.}
\rev{With the full contrast $\mathbf d=\mathbf d^{0}$, part of this distance leaks to the context term, and the target moves toward the candidates favored by the evidence term only $\operatorname{Corr}_{\mathbf p}(\mathbf d^{0},\mathbf d(\tau))$ times as far as with $\mathbf d=\mathbf d(\tau)$, to first order (\cref{sec:supp_budget}).}

\rev{The contrast should therefore be the evidence term alone, and the remaining question is how large $\tau$ should be.}
\rev{As $\tau$ grows, the masked regions cover more than the evidence, and $\mathbf d(\tau)$ approaches the full contrast $\mathbf d^{0}$ with its context.}
\rev{As $\tau$ shrinks, the masked regions miss part of the evidence.}
\rev{We therefore want the smallest $\tau$ that still covers most of the evidence.}
\rev{To measure this, let $\xi_\theta(\tau)$ denote the ratio of the prediction change caused by $I_\tau^-$ to the change caused by $I^0$ for the current student (\cref{eq:method_normalized_feedback}), which is one at $\tau=1$ and falls toward zero as $\tau$ decreases.}
\rev{We take the smallest $\tau$ that keeps this ratio above a level $\xi^\star$:}
\begin{equation}
    \tau^\star(\theta)=\min\{\tau\in[0,1]:\xi_\theta(\tau)\ge\xi^\star\}.
    \label{eq:motivation_minimal_mask}
\end{equation}
\rev{Since $\xi_\theta$ is measured on the current student, $\tau^\star$ changes as the student learns.}
\rev{\ours{} therefore uses the evidence term $\mathbf d(\tau)$ as its contrast (\cref{sec:method_overview}) and keeps $\tau$ near $\tau^\star$ by feedback (\cref{sec:method_second}).}

\section{Method}
\label{sec:method}

In this section, we present \ours{}, a framework in which the evolving student designs the visual curriculum that defines the self-teacher target (\cref{fig:framework}).
We first formulate the teacher--student asymmetry defined by the student (\cref{sec:method_overview}), and then address which regions the self-teacher \rev{masks} (\cref{sec:method_first}), how fast these regions are revealed as the student improves (\cref{sec:method_second}), and how the resulting fine-grained target is transferred to the student (\cref{sec:method_third}).

\subsection{Overview}
\label{sec:method_overview}

\rev{\ours{} builds on the OPSD objective (\cref{eq:prelim_opsd_objective}) and on the contrastive target of \cref{sec:related_visual_opsd}.}
\rev{The distinct feature of \ours{} lies in who sets the reference: existing methods set it by region labels or by a rule fixed before training, whereas in \ours{} the current student sets it through the negative reference view $I_\tau^-$:}
\begin{equation}
    \mathbf d_t
    =
    \log\mathbf p_{\widetilde\theta,t}^{I}
    -
    \log\mathbf p_{\widetilde\theta,t}^{\textcolor{refgreen}{I_\tau^-}}.
    \label{eq:method_concept}
\end{equation}
\rev{\Cref{eq:method_concept} has the form of \cref{eq:background_asymmetry_predictive_contrast}, but its reference (green) is no longer fixed.}
\rev{The view $I_\tau^-(y;\widetilde\theta)$ masks the fraction $\tau$ of image regions that the current student considers most important for its response $y$.}
\rev{It is rebuilt for every sampled response, so the reference adapts to the student.}
\rev{We measure this importance by the \emph{response-guided score} of \cref{sec:method_first}, and $\mathbf d_t$ is the evidence term $\mathbf d(\tau)$ of \cref{eq:motivation_decomposition}.}

\subsection{\rev{Response-Guided Negative Reference View}}
\label{sec:method_first}
\rev{This section describes how the student builds the negative reference view $I_\tau^-$: it scores every visual token by how much its sampled response relies on it, and masks the highest-scoring fraction $\tau$.}

\noindent\textbf{\rev{Response-guided score.}} \rev{For each token $y_t$ of a sampled response $y=(y_1,\ldots,y_L)$, let $\bar{\mathbf A}_t\in\mathbb R^N$ be its average attention map over the $N$ visual tokens of $I$, which shows where the student looks for $y_t$.}
Since response tokens differ in how strongly their predictions depend on visual evidence, \rev{we weight each map by $\beta_t$:}
\begin{equation}
    \beta_t = \frac{g_t}{\sum_{k=1}^{L}g_k},
    \qquad
    g_t =
    \left|
        \log\frac{\pi_\theta(y_t\mid I,x,y_{<t})}
                 {\pi_\theta(y_t\mid I^0,x,y_{<t})}
    \right|,
    \label{eq:method_response_weights}
\end{equation}
\rev{where the visual sensitivity $g_t$ is the change in the log probability of $y_t$ when $I$ is replaced with the fully masked image $I^0$.}
\rev{A large $\beta_t$ means that $y_t$ is predicted from the image, so its map points to visual evidence.}
\rev{The response-guided score of visual token $j$ is the weighted average of the maps:}
\begin{equation}
    \sigma_j=\sum_{t=1}^{L}\beta_t\,[\bar{\mathbf A}_t]_j ,
    \label{eq:method_patch_scores}
\end{equation}
\rev{so a visual token scores high when the response tokens that depend on the image attend to it.}

\noindent\textbf{\rev{Negative reference view.}} \rev{The score decides which visual tokens are masked.}
\rev{Since $\sigma_j$ sums over all response tokens, one mask is built per sampled response $y$ and shared by all its positions $t$.}
\rev{Let $\mathcal M_\tau(y)$ be the set of the $\lceil\tau N\rceil$ visual tokens with the highest scores.}
\rev{The negative reference view replaces their image patches with gray patches and keeps the rest of the image:}
\begin{equation}
    I_\tau^-(y;\widetilde\theta)=\operatorname{mask}\bigl(I,\mathcal M_\tau(y)\bigr).
    \label{eq:method_negative_view}
\end{equation}
\rev{The masked tokens are those that the response relies on most, so they approximate its evidence (\cref{sec:motivation_attention}), and the contrast $\mathbf d_t$ between $I$ and $I_\tau^-$ (\cref{eq:method_concept}) is the evidence term of \cref{eq:motivation_decomposition}.}
\rev{The contrastive target then tilts the self-teacher prediction by $\mathbf d_t$:}
\begin{equation}
    [\mathbf p_{\widetilde\theta,t}^{T}]_v
    \propto [\mathbf p_{\widetilde\theta,t}^{I}]_v
    \;\exp\bigl(\alpha \cdot [\mathbf d_t]_v\bigr).
    \label{eq:method_target}
\end{equation}
\rev{A candidate token $v$ that loses probability when these tokens are masked has a positive $[\mathbf d_t]_v$ and gains weight in the target, and the KL bound of \cref{sec:motivation_budget} limits $\alpha>0$.}
\rev{Thus, for every sampled response, the student itself decides what its self-teacher masks.}

\subsection{\rev{Student-Paced Revelation by Feedback Control}}
\label{sec:method_second}
\begin{figure}[t]
    \centering
    \includegraphics[width=\linewidth]{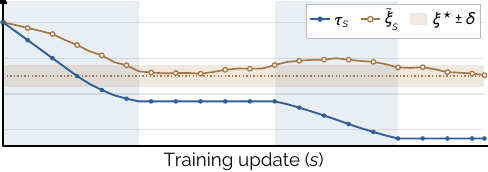}
    \caption{\textbf{\rev{Masking fraction under feedback control (Qwen3.5-4B).}} \rev{$\tau_s$ decreases (blue shading) only while the smoothed ratio $\bar\xi_s$ is above the band $\xi^\star\pm\delta$ (brown).}}
    \label{fig:controller_trajectory}
\end{figure}

\rev{With $I_\tau^-$ built, the remaining choice is the masking fraction $\tau$.}
\rev{\Cref{sec:motivation_budget} shows that $\tau$ should stay near $\tau^\star$, the smallest fraction that keeps the ratio $\xi_\theta(\tau)$ above the level $\xi^\star$ (\cref{eq:motivation_minimal_mask}), and that $\tau^\star$ changes as the student learns.}
\rev{A fixed $\tau$ cannot follow it.}
\rev{We therefore start training from the fully masked view, $\tau=1$, and adjust $\tau$ after every update by feedback: we measure this ratio on the current student, and reveal or mask tokens until it returns to $\xi^\star$.}

\rev{We estimate the ratio at every training update $s$ with its masking fraction $\tau_s$.}
\rev{For each sampled response $y$:}
\begin{equation}
\begin{aligned}
\xi_s(y)
&= \frac{\Delta_y(I_{\tau_s}^-)}
         {\Delta_y(I^0)+\varepsilon},\\
\Delta_y(J)
&= \frac{1}{L}\sum_{t=1}^{L}
D\!\left(\mathbf p_{\widetilde\theta,t}^{I}
\,\|\,\mathbf p_{\widetilde\theta,t}^{J}\right),
\end{aligned}
\label{eq:method_normalized_feedback}
\end{equation}
\rev{where $\Delta_y(J)$ is the change of the self-teacher prediction along $y$ when $I$ is replaced with an image $J$, $D$ is the Jensen--Shannon divergence, which is symmetric and bounded and is the measure of \cref{sec:motivation_attention}, and $\varepsilon$ is a small constant.}
\rev{The ratio $\xi_s(y)$ is thus the part of the full-masking effect that the masked tokens alone produce: near one, they hold nearly all the visual evidence of the response.}

\rev{To reduce the noise of a single minibatch, the controller uses $\bar\xi_s$, the minibatch median of $\xi_s(y)$ smoothed over updates.}
\rev{If $\bar\xi_s$ exceeds $\xi^\star$ by more than a tolerance $\delta$, the mask holds more than needed, so $\tau$ decreases and the lowest-scoring masked tokens are revealed; if it falls below $\xi^\star$ by more than $\delta$, $\tau$ increases; otherwise $\tau$ is kept (full algorithm in \cref{sec:supp_implementation}).}
\rev{In \cref{fig:controller_trajectory}, $\tau_s$ decreases from one while $\bar\xi_s$ is above the band $\xi^\star\pm\delta$, holds once $\bar\xi_s$ enters the band, and decreases again when $\bar\xi_s$ later rises above it.}
\rev{The pace of revelation thus follows the student, not a fixed schedule.}

\begin{table*}[!t]
    \centering
    \caption{\textbf{Main results with Vision-OPD6K training.}
    Base is the backbone without post-training, scores are accuracies (\%), and Avg.\ is the mean over the ten benchmarks.
    Within each block, \textbf{bold} and \underline{underline} mark the best and second-best results.}
    \label{tab:main_qwen35_4b}
    \small
    \setlength{\tabcolsep}{2pt}
    \renewcommand{\arraystretch}{1.05}
    \providecommand{\unmeasuredscore}{\textemdash}
    \providecommand{\pendingscore}{TBD}
    \definecolor{mainTableBand}{RGB}{244,247,251}
    \definecolor{mainTableOurs}{RGB}{218,239,226}
    \newlength{\mainTableContentWidth}
    \setlength{\mainTableContentWidth}{\textwidth}
    \addtolength{\mainTableContentWidth}{-26\tabcolsep}
    \addtolength{\mainTableContentWidth}{-\arrayrulewidth}
    \arrayrulecolor{black}
    \newcolumntype{L}[1]{>{\raggedright\arraybackslash}m{#1}}
    \newcolumntype{C}[1]{>{\centering\arraybackslash}m{#1}}
    \begin{NiceTabular}{
        L{.1\mainTableContentWidth}
        C{.065\mainTableContentWidth}
        C{.05\mainTableContentWidth}
        C{.1\mainTableContentWidth}
        C{.055\mainTableContentWidth}
        C{.055\mainTableContentWidth}
        C{.093\mainTableContentWidth}
        C{.093\mainTableContentWidth}
        C{.065\mainTableContentWidth}
        C{.068\mainTableContentWidth}
        C{.088\mainTableContentWidth}
        C{.1\mainTableContentWidth}
        C{.06\mainTableContentWidth}}
    \CodeBefore
        \rectanglecolor{mainTableBand}{3-1}{4-13}
        \rowcolor{mainTableBand}{10,23}
        \rectanglecolor{mainTableBand}{16-1}{17-13}
        \rowcolor{mainTableOurs}{9,15,22,28}
    \Body
        \toprule
        \Block[l]{2-1}{\textbf{Method}} & \Block{2-1}{\textbf{Param.}}
        & \Block[C,v-center]{1-8}{\textbf{Perception}} & & & & & & &
        & \Block[C,v-center]{1-2}{\textbf{Reasoning}} & & \Block{2-1}{\textbf{Avg.}} \\
        \cmidrule(lr){3-10}\cmidrule(lr){11-12}
        & & V$^*$ & ZoomBench & HR4K & HR8K & MME-RW-EN & MME-RW-CN
        & BLINK & MMStar & MathVista & MathVision & \\
        \cmidrule(r){1-1}\cmidrule(lr){2-2}\cmidrule(lr){3-10}\cmidrule(lr){11-12}\cmidrule(lr){13-13}
        \Block{1-12}{\textit{Qwen3-VL-Based Models}} &  &  &  &  &  &  &  &  &  &  &  & \\
        \Block{1-12}{\textbf{2B Scale}} &  &  &  &  &  &  &  &  &  &  &  & \\
        Base & 2B
        & 76.44 & 41.89 & 74.50 & 72.00
        & 59.42 & 56.70 & 52.66 & \underline{61.27}
        & 57.20 & 17.01
        & 56.91 \\
        OPSD~\cite{zhao2026opsd} & 2B
        & 75.92 & 42.37 & \textbf{76.00} & \underline{72.38}
        & 59.47 & 58.22 & 51.71 & \textbf{63.53}
        & 55.10 & 13.65
        & 56.84 \\
        VCSD~\cite{vcsd2026} & 2B
        & \underline{76.96} & \underline{46.04} & 74.75 & 70.38
        & 62.52 & \underline{61.25} & \underline{52.81} & 60.07
        & \textbf{60.60} & \textbf{21.51}
        & \underline{58.69} \\
        S$^2$VOPD~\cite{s2vopd2026} & 2B
        & \textbf{80.63} & \textbf{47.57} & 73.63 & 68.38
        & \textbf{62.68} & \textbf{62.02} & 52.24 & 59.47
        & 56.80 & 16.81
        & 58.02 \\
        \textbf{Ours} & 2B
        & \textbf{80.63} & 45.44 & \underline{75.50} & \textbf{72.88}
        & \underline{62.59} & 59.37 & \textbf{54.87} & 60.67
        & \underline{59.60} & \underline{19.84}
        & \textbf{59.14} \\
        \midrule
        \Block{1-12}{\textbf{4B Scale}} &  &  &  &  &  &  &  &  &  &  &  & \\
        Base & 4B
        & 81.68 & 45.09 & 80.38 & 75.00
        & 63.31 & 63.11 & \underline{66.39} & 73.60
        & 71.90 & 42.07
        & 66.25 \\
        OPSD~\cite{zhao2026opsd} & 4B
        & 81.15 & 45.44 & 78.88 & \underline{77.25}
        & 63.09 & 63.14 & \textbf{66.54} & 72.07
        & 71.30 & 32.40
        & 65.13 \\
        VCSD~\cite{vcsd2026} & 4B
        & 81.68 & 48.28 & \textbf{83.88} & 75.25
        & \textbf{67.49} & \textbf{67.16} & 66.07 & \underline{74.33}
        & \underline{73.10} & \underline{44.84}
        & \underline{68.21} \\
        S$^2$VOPD~\cite{s2vopd2026} & 4B
        & \textbf{85.34} & \textbf{50.77} & 79.00 & 72.38
        & \underline{67.40} & \underline{67.11} & 65.12 & 71.40
        & 71.20 & 41.32
        & 67.10 \\
        \textbf{Ours} & 4B
        & \underline{84.29} & \underline{49.35} & \underline{83.38} & \textbf{80.50}
        & 66.73 & 66.86 & 65.91 & \textbf{76.60}
        & \textbf{76.80} & \textbf{49.84}
        & \textbf{70.03} \\
        \midrule
        \Block{1-12}{\textit{Qwen3.5-Based Models}} &  &  &  &  &  &  &  &  &  &  &  & \\
        \Block{1-12}{\textbf{2B Scale}} &  &  &  &  &  &  &  &  &  &  &  & \\
        Base & 2B
        & 75.92 & 43.79 & 76.50 & 76.75
        & 67.33 & 53.03 & 52.24 & \underline{75.60}
        & 74.80 & 38.59
        & 63.46 \\
        OPSD~\cite{zhao2026opsd} & 2B
        & 76.44 & 40.59 & 77.00 & 74.50
        & 67.84 & 56.45 & 52.92 & 70.67
        & 68.20 & 24.87
        & 60.95 \\
        VCSD~\cite{vcsd2026} & 2B
        & \underline{86.91} & 47.57 & \textbf{83.50} & \underline{78.50}
        & \textbf{73.45} & \textbf{68.89} & \textbf{63.49} & 75.40
        & \underline{77.90} & \underline{40.49}
        & \textbf{69.61} \\
        S$^2$VOPD~\cite{s2vopd2026} & 2B
        & \underline{86.91} & \textbf{51.48} & 76.38 & 74.25
        & 70.62 & 62.55 & 54.60 & 72.67
        & 73.80 & 36.38
        & 65.96 \\
        \textbf{Ours} & 2B
        & \textbf{87.96} & \underline{48.28} & \underline{79.75} & \textbf{78.88}
        & \underline{72.46} & \underline{68.68} & \underline{61.86} & \textbf{76.40}
        & \textbf{78.30} & \textbf{42.83}
        & \underline{69.54} \\
        \midrule
        \Block{1-12}{\textbf{4B Scale}} &  &  &  &  &  &  &  &  &  &  &  & \\
        Base & 4B
        & 82.72 & 48.40 & 84.13 & \textbf{82.50}
        & 63.76 & 63.73 & 64.39 & 79.33
        & 82.90 & 63.62
        & 71.55 \\
        OPSD~\cite{zhao2026opsd} & 4B
        & 85.34 & 49.11 & 84.13 & 78.50
        & 55.82 & 65.30 & 62.18 & 77.33
        & 79.10 & 57.57
        & 69.44 \\
        VCSD~\cite{vcsd2026} & 4B
        & 85.86 & 53.96 & \textbf{87.63} & \underline{81.13}
        & \underline{77.37} & 69.97 & \textbf{66.70} & \underline{80.73}
        & \underline{83.20} & \underline{66.22}
        & \underline{75.28} \\
        S$^2$VOPD~\cite{s2vopd2026} & 4B
        & \textbf{91.09} & \underline{54.08} & 82.75 & 78.88
        & 76.73 & \underline{71.88} & 64.54 & 80.13
        & 82.40 & 62.83
        & 74.53 \\
        \textbf{Ours} & 4B
        & \underline{88.48} & \textbf{54.79} & \underline{86.50} & \textbf{82.50}
        & \textbf{78.49} & \textbf{75.61} & \underline{66.60} & \textbf{81.00}
        & \textbf{83.80} & \textbf{66.58}
        & \textbf{76.44} \\
        \bottomrule
    \end{NiceTabular}
\end{table*}

\subsection{Training Objective: \texorpdfstring{C(SD)\textsuperscript{\textbf{2}}}{C(SD)2}}
\label{sec:method_third}
\rev{With $I_\tau^-$ and $\tau$ set, the target of \cref{eq:method_target} is determined, and this section describes how to distill it into the student.}
\rev{The target differs from the student prediction only slightly: since the self-teacher shares parameters with the student, the two differ only on the few candidates that the mask changes.}
\rev{Divergences on softmax-normalized distributions barely register such changes, which is why we build on CSD (\cref{sec:background_training}).}
\rev{With its default student weights, however, CSD has the same gradient as reverse KL (\cref{sec:supp_csd_reverse_kl}), and its other choices, teacher or uniform weights, are fixed in advance~\cite{kim2026csd}.}

\rev{We therefore propose \csdsd{}, which keeps the second pair weight at the student prediction and computes the first pair weight at every response position from how strongly the mask changes each candidate.}

\rev{\noindent\textbf{Per-candidate loss.} Let $[\mathbf r_t]_v=\log\bigl([\mathbf p_{\widetilde\theta,t}^{T}]_v/[\mathbf p_{\theta,t}^{S}]_v\bigr)$ be the log ratio of the target to the student for candidate $v$, as in \cref{eq:prelim_csd}.}
\rev{With $\omega_2=\mathbf p_{\widetilde\theta,t}^{I}$, the CSD loss of \cref{eq:prelim_csd} is a weighted sum over candidates:}
\begin{equation}
    \begin{aligned}
    \mathcal L_{\mathrm{CSD},t}&=\frac12\sum_{v\in\mathcal V}\omega_1(v)\bigl(m_t(v)+\bar m_t\bigr),\\
    m_t(v)&=\bigl([\mathbf r_t]_v-\mathbb E_{u\sim\mathbf p_{\widetilde\theta,t}^{I}}[\mathbf r_t]_u\bigr)^2,
    \end{aligned}
    \label{eq:method_csdsd_score}
\end{equation}
\rev{where $m_t(v)$ is the loss on candidate $v$, $\bar m_t$ is its mean under $\mathbf p_{\widetilde\theta,t}^{I}$, and $\omega_1$ only decides how much each candidate counts.}
\rev{At the current step the student prediction equals $\mathbf p_{\widetilde\theta,t}^{I}$, so \cref{eq:method_target} gives $[\mathbf r_t]_v=\alpha[\mathbf d_t]_v$ up to a constant shared by all candidates, and $m_t(v)$ is large for the candidates that the mask changes most.}

\rev{\noindent\textbf{Student-defined weight.} CSD with student weights counts these losses by the student prediction, whereas \csdsd{} raises the weight of the candidates whose loss is above average and lowers the others:}
\begin{equation}
    \begin{aligned}
        [\mathbf w_t]_v&=[\mathbf p_{\widetilde\theta,t}^{I}]_v\bigl(1+\kappa_t\bigl(m_t(v)-\bar m_t\bigr)\bigr),\\
        \kappa_t&=\min\bigl\{\sqrt{2b_t/\operatorname{Var}(m_t)},\;1/\bar m_t\bigr\},
    \end{aligned}
    \label{eq:method_csdsd_weight}
\end{equation}
\rev{where $\kappa_t$ sets the strength of the tilt, $\operatorname{Var}(m_t)$ is the variance of $m_t$ under $\mathbf p_{\widetilde\theta,t}^{I}$, and $b_t=\rho\,D_{\mathrm{KL}}(\mathbf p_{\widetilde\theta,t}^{T}\|\mathbf p_{\widetilde\theta,t}^{I})$ with $\rho\geq0$ is a budget.}
\rev{The weight thus departs from the student weights ($\kappa_t=0$) only where the target departs from the student, and \cref{sec:supp_csdsd_weight} derives $\kappa_t$ as the largest tilt within the budget with nonnegative weights.}

\rev{\noindent\textbf{Objective.} The objective of \ours{} is then:}
\begin{equation}
    \begin{aligned}
    &\mathcal L_{\mathrm{C(SD)^2}}(\theta)
    =\mathbb E_{\begin{subarray}{l}
        (I,x)\sim\mathcal D\\
        y\sim\pi_{\theta}(\cdot\mid I,x)
    \end{subarray}}
    \!\Bigl[\frac{1}{L}\sum_{t=1}^{L}\ell_t(\theta)\Bigr],\\
    &\ell_t(\theta)=\frac14\sum_{u,v\in\mathcal V}
      [\mathbf w_t]_u[\mathbf p_{\widetilde\theta,t}^{I}]_v
      \bigl([\mathbf r_t]_u-[\mathbf r_t]_v\bigr)^2.
    \end{aligned}
    \label{eq:method_csdsd_loss}
\end{equation}
\rev{where $\ell_t(\theta)$ is the loss at response position $t$, which has the form of \cref{eq:prelim_csd} with $\omega_1=\mathbf w_t$ and $\omega_2=\mathbf p_{\widetilde\theta,t}^{I}$, both detached.}
\rev{This objective trains the student to match the target mainly on the candidates that the mask changes, so the student decides not only the target but also what the loss emphasizes.}
\rev{The factor $\tfrac14$ matches the reverse-KL gradient at $\rho=0$ (\cref{sec:supp_csd_reverse_kl}), and since the weights depend on the target only through the log ratio, \csdsd{} applies to any detached target, as evaluated in \cref{sec:experiments}.}

\section{Experiments}
\label{sec:experiments}

\subsection{Experimental Setup}
\label{sec:experimental_setup}

\noindent\textbf{Setup.} Experiments cover Qwen3-VL-2B/4B-Instruct~\cite{bai2025qwen3vl} and Qwen3.5-2B/4B~\cite{qwen2026qwen35}, which span two model families and two parameter scales.
All methods within a backbone share the initialization, data, and number of updates.

\noindent\textbf{Baselines.} The baselines represent the three forms of teacher--student asymmetry in \cref{sec:related_visual_opsd} without region-level supervision.
OPSD~\cite{zhao2026opsd} gives the self-teacher the reference answer as textual privileged context, S$^2$VOPD~\cite{s2vopd2026} restricts the student input with stochastic augmentations, and VCSD~\cite{vcsd2026} builds the target by contrasting predictions under the original image and a \rev{fully masked} reference.
VCSD, the closest baseline, shares the \rev{contrastive target} of \ours{} but fixes the reference image.

\noindent\textbf{Dataset.} Training uses the 6,241 \rev{fine-grained} single-image questions in Vision-OPD6K~\cite{visionopd2026}.
Evaluation covers ten benchmarks on visual perception (V$^*$~\cite{wu2024vstar}, ZoomBench~\cite{wei2026zwz}, HR-Bench 4K/8K~\cite{wang2025hrbench}, MME-RealWorld-EN/CN~\cite{zhang2025mmerealworld}, BLINK~\cite{fu2024blink}, MMStar~\cite{chen2024mmstar}) and mathematical reasoning (MathVista~\cite{lu2024mathvista}, MathVision\rev{~\cite{wang2024mathvision}}).

\noindent\textbf{Metric.} Answers from greedy decoding with up to 8,192 tokens are scored by rule-based matching, and GPT-OSS-120B~\cite{openai2025gptoss} judges only the responses unresolved by the rules.
We report accuracy (\%), and Avg.\ is the mean over the ten benchmarks in \cref{tab:main_qwen35_4b} and over the five benchmarks shown in the ablation tables.

\noindent\textbf{Implementation Details.} %
The student is optimized with AdamW for 80 updates at a peak learning rate of $2{\times}10^{-7}$, and each update samples one response at temperature 1.0 for 96 prompts.
Target construction keeps the 100 most probable tokens with an aggregated tail, caps the contrast strength $\alpha=1$ by a KL \rev{bound} of 0.1, and uses $\rho=1$ in \csdsd{}.
The masking fraction stays at $\tau=1$ for 26 updates before the feedback controller with \rev{level} $\xi^\star=0.85$ adjusts $\tau$, and \cref{sec:supp_implementation} lists the remaining hyperparameters.

\subsection{Main Results}
\label{sec:main_comparison}
Over the ten benchmarks, \ours{} improves the average accuracy of the base model in all four settings, by 2.23 and 3.78 points on Qwen3-VL-2B/4B and by 6.08 and 4.89 points on Qwen3.5-2B/4B (\cref{tab:main_qwen35_4b}).
These gains are consistent across benchmarks, as \ours{} improves over the base model on 37 of the 40 benchmark--setting pairs and matches it on one.
Among visual OPSD methods, \ours{} achieves the highest average in three of the four settings\rev{, gaining 0.45 to 1.82 points over VCSD, which shares the contrastive target but fixes the reference view, and staying within 0.07 points of it on Qwen3.5-2B}.
OPSD, which conditions the self-teacher on the reference answer, lowers the average in all four settings\rev{, by up to 2.51 points}, mainly through the reasoning benchmarks, indicating that textual privileged context provides limited guidance for perceiving fine-grained visual details.

\begin{table}[t]
    \centering
    \caption{\textbf{\rev{Effect of the visual curriculum} on Qwen3-VL-4B.}
    Fixed $\tau$ disables the controller ($\tau=1$ \rev{masks} the whole image), Random masks as many tokens as Ours at random locations, and Linear schedules visit the same fractions in a fixed order.
    \rev{Marks follow \cref{tab:main_qwen35_4b}, and} \cref{sec:supp_ablation_full} reports all benchmarks.}
    \label{tab:schedule_controls}
    \small
    \setlength{\tabcolsep}{2.4pt}
    \providecommand{\pendingscore}{TBD}
    \definecolor{ablationTableOurs}{RGB}{218,239,226}
    \begin{NiceTabular}{lcccccc}
    \CodeBefore
        \rowcolor{ablationTableOurs}{9}
    \Body
        \toprule
        Condition & V$^*$ & Zoom & HR4K & HR8K & MathVista & Avg. \\
        \cmidrule(r){1-1}\cmidrule(lr){2-6}\cmidrule(lr){7-7}
        Fixed $\tau=1$ & 80.63 & \underline{49.23} & 83.38 & 79.50 & \underline{76.70} & 73.89 \\
        Fixed $\tau=0.75$ & 82.72 & 48.76 & \underline{84.50} & \textbf{81.88} & 76.20 & \underline{74.81} \\
        Fixed $\tau=0.5$ & \underline{83.77} & 48.17 & 84.00 & \underline{81.25} & 74.90 & 74.42 \\
        Fixed $\tau=0.25$ & 83.25 & 48.05 & 84.13 & 80.00 & 75.20 & 74.13 \\
        \midrule
        Random & 81.15 & \underline{49.23} & 83.75 & 77.88 & 76.40 & 73.68 \\
        Linear & \underline{83.77} & 48.52 & 82.88 & 81.00 & 75.70 & 74.37 \\
        Reverse linear & 82.72 & 48.40 & \textbf{85.00} & 79.88 & 75.90 & 74.38 \\
        \midrule
        \textbf{Ours} & \textbf{84.29} & \textbf{49.35} & 83.38 & 80.50 & \textbf{76.80} & \textbf{74.86} \\
        \bottomrule
    \end{NiceTabular}
\end{table}

Although training uses only questions on fine-grained visual details, the improvements extend from perception to visual mathematical reasoning.
On the eight perception benchmarks, the average gain over the base model ranges from 2.13 to \rev{6.64} points across the four settings.
On the two reasoning benchmarks, the gain \rev{ranges from 1.93 to 6.33 points}, and the reasoning average of \ours{} is the highest in three settings, together with the highest MathVision score on Qwen3-VL-4B and both Qwen3.5 models.

S$^2$VOPD attains the highest V$^*$ or ZoomBench score in every setting but falls below the base model on HR-Bench 8K and on both reasoning benchmarks in every setting, whereas \ours{} leaves the student input unchanged and has a higher average in every setting.

\subsection{Ablation Study}
To analyze the effect of each component, we conduct ablation studies on Qwen3-VL-4B with V$^*$, ZoomBench, and HR-Bench 4K/8K, which match the fine-grained focus of Vision-OPD6K, and transfer to reasoning on MathVista.

\noindent\textbf{\rev{Effect of the visual curriculum.}} \rev{To validate that the student should decide where and how much to mask,} \Cref{tab:schedule_controls} varies where and how much the \rev{negative reference view} \rev{masks} while keeping the objective fixed.
\rev{Masking} the \rev{top-ranked} regions outperforms full \rev{masking ($\tau=1$)} at every fixed fraction below one (74.13 to 74.81 versus 73.89), whereas random masking of the same amount \rev{falls below it} (73.68), so \rev{where to mask matters}.
The pace also matters, as Linear and Reverse linear schedules over the same fractions reach only 74.37 and 74.38\rev{, whereas pacing by student feedback} attains the highest average (74.86)\rev{, matching the best tuned fraction ($\tau=0.75$, 74.81) without tuning $\tau$}, together with the best V$^*$, ZoomBench, and MathVista scores.

\begin{table}[t]
    \centering
    \caption{\textbf{\rev{Effect of \csdsd{}} on Qwen3-VL-4B.}
    All rows share the visual curriculum, and Ours is \csdsd{} with $\rho=1$.
    Columns and marks follow \cref{tab:schedule_controls}.}
    \label{tab:loss_reweighting}
    \small
    \setlength{\tabcolsep}{2.4pt}
    \providecommand{\pendingscore}{TBD}
    \definecolor{ablationTableOurs}{RGB}{218,239,226}
    \begin{NiceTabular}{lcccccc}
    \CodeBefore
        \rowcolor{ablationTableOurs}{5}
    \Body
        \toprule
        Objective & V$^*$ & Zoom & HR4K & HR8K & MathVista & Avg. \\
        \cmidrule(r){1-1}\cmidrule(lr){2-6}\cmidrule(lr){7-7}
        Forward KL & \underline{83.25} & 48.17 & \textbf{83.50} & 79.38 & 75.10 & 73.88 \\
        Reverse KL & 82.72 & 48.17 & \underline{83.38} & \textbf{80.64} & 75.40 & \underline{74.06} \\
        CSD($S,S$) & \underline{83.25} & \underline{48.28} & 82.75 & 80.25 & \underline{75.60} & 74.03 \\
        \textbf{Ours} & \textbf{84.29} & \textbf{49.35} & \underline{83.38} & \underline{80.50} & \textbf{76.80} & \textbf{74.86} \\
        \bottomrule
    \end{NiceTabular}
\end{table}

\begin{table}[t]
    \centering
    \caption{\textbf{\rev{Effect of $\rho$ in} \csdsd{} on Qwen3-VL-4B.}
    $\rho=0$ reduces to CSD($S,S$).
    Columns and marks follow \cref{tab:schedule_controls}.}
    \label{tab:ablation_rho}
    \small
    \setlength{\tabcolsep}{2.4pt}
    \providecommand{\pendingscore}{TBD}
    \definecolor{ablationTableOurs}{RGB}{218,239,226}
    \begin{NiceTabular}{lcccccc}
    \CodeBefore
        \rowcolor{ablationTableOurs}{4}
    \Body
        \toprule
        $\rho$ & V$^*$ & Zoom & HR4K & HR8K & MathVista & Avg. \\
        \cmidrule(r){1-1}\cmidrule(lr){2-6}\cmidrule(lr){7-7}
        $0$ (CSD($S,S$)) & \underline{83.25} & \underline{48.28} & 82.75 & 80.25 & 75.60 & 74.03 \\
        $0.5$ & \textbf{84.29} & \underline{48.28} & 83.25 & \textbf{81.75} & \textbf{76.90} & \textbf{74.89} \\
        $1$ (\textbf{Ours}) & \textbf{84.29} & \textbf{49.35} & \underline{83.38} & \underline{80.50} & \underline{76.80} & \underline{74.86} \\
        $2$ & 82.72 & 48.05 & \textbf{83.63} & \underline{80.50} & 76.60 & 74.30 \\
        \bottomrule
    \end{NiceTabular}
\end{table}

\paragraph{\rev{Effect of \csdsd{}.}}
\rev{To validate that the loss should emphasize the candidates that the mask changes,} \Cref{tab:loss_reweighting} changes only the distillation objective under the same visual curriculum.
Replacing the divergence changes the average by at most 0.18 points, with Reverse KL (74.06) and CSD($S,S$) (74.03) slightly above Forward KL (73.88), consistent with the local gradient shared by the two objectives at the current student (\cref{sec:supp_csd_reverse_kl}).
Changing only the first pair weight of CSD($S,S$), \csdsd{} instead raises the average to 74.86, 0.80 points above the best divergence, with the best V$^*$, ZoomBench, and MathVista scores.
The gain thus comes from weighting candidate pairs by student--target disagreement rather than from the choice of divergence.

\paragraph{\rev{Effect of $\rho$ in \csdsd{}.}}
\rev{To study how far the pair weights of \csdsd{} should depart from the student prediction, \cref{tab:ablation_rho} varies the budget $\rho$ in \cref{eq:method_csdsd_weight}, where $\rho=0$ recovers CSD($S,S$).}
\rev{Budgets of $\rho=0.5$ and $\rho=1$} raise the average by more than 0.8 points, from 74.03 to 74.89 and 74.86, \rev{and $\rho=1$ improves every benchmark over $\rho=0$, whereas a larger budget of $\rho=2$ gains only 0.27 points.}
Since \rev{$\rho=0.5$ and $\rho=1$} differ by only 0.03 points, \csdsd{} needs no fine tuning of $\rho$ in this range.

\section{Conclusion}
\label{sec:conclusion}
\rev{In this paper, we proposed \ours{}, an on-policy self-distillation framework for vision-language models in which the student designs its own visual curriculum.}
\rev{Instead of region labels or visual conditions fixed before training, the student decides which regions the negative reference view masks, from its response attention, and how fast they are revealed, from its feedback.}
\rev{To transfer the resulting target, we further proposed \csdsd{}, which reweights CSD toward the candidates that the mask changes, so that the student also decides what the loss emphasizes.
Across two model families and two scales, \ours{} improved every base model from image--question pairs alone, and the ablations confirmed that both the student-paced curriculum and \csdsd{} contribute.
These results suggest that the student can supply its own curriculum in self-distillation.}

\paragraph*{LLM Usage Statement}

We used commercial large language models (ChatGPT and Claude) to assist with manuscript drafting and language refinement, including wording, grammar, and consistency, as well as the preparation of LaTeX tables and schematic figures.
The authors supervised and directed the use of these tools and verified each statement against the corresponding experimental results and cited sources.
The authors assume full responsibility for the accuracy and integrity of the manuscript, including its scientific claims, references, reported results, and conclusions.

{
    \small
    \bibliographystyle{ieeenat_fullname}
    \bibliography{main,references}
}

\ifpapersupplement
    \clearpage
\appendix

\raggedbottom
\makeatletter
\DeclareRobustCommand{\supphang}{\setbox\z@\hbox{.~}\advance\hangindent-1em \advance\hangindent\wd\z@}
\def\cvprsect#1{\cvprsection{\texorpdfstring{\hskip -1em.~\supphang}{}#1}}
\def\cvprsubsect#1{\cvprsubsection{\texorpdfstring{\hskip -1em.~\supphang}{}#1}}
\makeatother

\makeatletter
\edef\supp@mark{\write\@auxout{\string\@writefile{suppmain}{equation=\arabic{equation},figure=\arabic{figure},table=\arabic{table}}}}
\supp@mark
\makeatother

\makeatletter
\expandafter\let\expandafter\supp@maincite\csname cite \endcsname
\newcommand{\supp@prefixkeys}[1]{%
    \def\supp@keys{}%
    \@for\supp@key:=#1\do{%
        \edef\supp@key{\expandafter\@firstofone\supp@key\@empty}%
        \edef\supp@keys{\ifx\supp@keys\@empty\else\supp@keys,\fi supp:\supp@key}}}
\DeclareRobustCommand{\cite}[2][]{{\@fileswfalse
    \supp@prefixkeys{#2}%
    \if\relax\detokenize{#1}\relax
        \edef\supp@call{\noexpand\supp@maincite{\supp@keys}}%
    \else
        \edef\supp@call{\noexpand\supp@maincite[\unexpanded{#1}]{\supp@keys}}%
    \fi
    \supp@call}}
\makeatother

\startcontents[appendix]
\makeatletter
\newbox\supp@tocbox
\newbox\supp@tocleft
\twocolumn[{%
    {\centering
    \Large
    \textbf{\thetitle}\\
    \vspace{0.5em}Supplementary Material \\
    \vspace{1.0em}
    \par}%
    \normalsize\normalfont
    \setbox\supp@tocbox=\vbox{%
        \hsize=0.47\textwidth \linewidth=\hsize \columnwidth=\hsize
        \parindent=\z@ \interlinepenalty=\@M
        \hypersetup{linkcolor=black}%
        \let\supp@lsubsection\l@subsection
        \def\l@subsection{\nobreak\supp@lsubsection}%
        \def\numberline#1{#1\hskip 1em}%
        \let\supphang\relax %
        \penalty\z@
        \printcontents[appendix]{}{1}{\setcounter{tocdepth}{2}}%
    }%
    \splittopskip=\ht\strutbox
    \vbadness=\@M
    \setbox\z@=\vsplit\supp@tocbox to \z@
    \dimen@=\ht\supp@tocbox \advance\dimen@\dp\supp@tocbox \divide\dimen@\tw@ \advance\dimen@ 3\baselineskip
    \setbox\supp@tocleft=\vsplit\supp@tocbox to \dimen@
    \hrule height 0.8pt
    \vspace{0.8em}
    {\large\bfseries Appendix Contents\par}%
    \vspace{0.2em}
    \hbox to \textwidth{\vtop{\unvbox\supp@tocleft}\hfil\vtop{\unvbox\supp@tocbox}}%
    \vspace{1.0em}
    \hrule height 0.8pt
    \vspace{1.6em}
}]
\makeatother

\section{Extended Related Work}
\label{sec:supp_related_work}
\paragraph{Visual on-policy self-distillation.}
On-policy distillation (OPD) supervises every token of a student-generated response with a teacher distribution~\cite{agarwal2024gkd,gu2024minillm,ko2024distillm,ko2025distillm2}, and has been extended to LVLMs with external text or vision-language teachers and with supervision that is reweighted, decomposed, or projected according to visual evidence~\cite{bousselham2026vold,yin2026hopd,liu2026vaopd,yoon2026decomposed,feng2026vcopd,xue2026fpopd}.
OPSD assigns both roles to one model and gives the self-teacher a reference solution or a reasoning trace~\cite{zhao2026opsd,shen2026purified,tian2026privilegedcontext,chen2026bsd,saadi2026mcpd}.
For LVLMs, the asymmetry is visual and takes the three forms of \cref{sec:related_visual_opsd}.
The self-teacher receives evidence-centered crops, visual-thought traces, or generated scene context~\cite{visionopd2026,pvd2026,chen2026basopd,li2026visualopsd,sick2026opst}, the student receives augmented, corrupted, lower-resolution, or token-reduced inputs~\cite{s2vopd2026,wang2026nopd,zhu2026rpopsd,li2026ltopd,jeddi2026scopd}, or predictions under two views are contrasted~\cite{vcsd2026,opdv2026,wang2026cvopd,vad2026,ead2026,venkatraman2026cvpd}.
The contrastive form originates in contrastive decoding~\cite{li2023contrastive}, which contrasts two models at every generation step, whereas contrastive self-distillation trains the contrast of two visual conditions into the model.
In these methods, the visual condition is set by region labels or by rules fixed before training.
\ours{} keeps the contrastive form, builds the negative reference view from the response attention of the current student, and requires no region labels or auxiliary model.

\paragraph{Curriculum and self-paced learning.}
Curriculum learning presents the training examples from easy to hard in an order fixed before training~\cite{bengio2009curriculum,hacohen2019power,soviany2022survey}.
Self-paced learning selects the examples from the loss of the current model~\cite{kumar2010selfpaced}, also in combination with a predefined curriculum~\cite{jiang2015spcl}, and later curricula follow the competence of the model~\cite{platanios2019competence} or choose the next task from the measured learning progress~\cite{graves2017automated,matiisen2020tscl}.
In knowledge distillation, a curriculum has been placed on the teacher, through intermediate checkpoints or assistant models~\cite{jin2019rco,mirzadeh2020takd}, and on the temperature of the loss~\cite{li2023ctkd}.
In OPD, the student view has been scheduled from crop to full image~\cite{pvd2026}, and training examples or teacher queries have been selected from statistics of the current student~\cite{qiu2026scc,chen2026basopd,sick2026opst}.
The proposed framework keeps the training examples and the order of the examples unchanged, and instead paces the negative reference view of the self-teacher, that is, the fraction of the image masked in this view.
As in self-paced learning, the current student sets the pace, but from the prediction change that the mask reproduces (\cref{eq:method_normalized_feedback}) instead of the training loss.

\paragraph{Masking strategies.}
Masked image modeling hides random patches of the input~\cite{he2022mae}, and later work chooses the hidden patches from teacher attention~\cite{kakogeorgiou2022attmask}, semantic parts~\cite{li2022semmae}, a predicted reconstruction loss~\cite{wang2023hpm}, or an adversarial masking function~\cite{shi2022adios}.
The mask also changes over training, from easier to harder reconstruction tasks~\cite{li2022semmae,madan2024clmae} or through a scheduled masking ratio in masked language modeling~\cite{yang2023masking}.
Erasing discriminative regions~\cite{wei2017erasing} or random patches~\cite{singh2017hideandseek} forces a classifier to use the remaining evidence.
In knowledge distillation, masking has been applied to the student features~\cite{yang2022mgd} and to the teacher-input patches with low student attention~\cite{son2024maskedkd}, and student-guided refinement selects the knowledge that the teacher transfers~\cite{shen2024sokd}.
Closest to our setting, Hide to See~\cite{yu2026hidetosee} masks the reasoning-prefix tokens that the student attends to most in the student input and sets a self-paced masking budget from the teacher--student divergence, so that the student relies on the image.
\ours{} instead masks image regions, and only in the negative reference view of the self-teacher, and sets one masking fraction over training from the prediction change relative to the fully masked image, since a self-teacher with shared parameters has no divergence from the student on the same input.
Unlike input masking, this mask leaves the student input identical in training and inference and enters only the target, through the contrast of \cref{eq:method_concept}.

\section{Local Gradient Relation between CSD and Reverse KL}
\label{sec:supp_csd_reverse_kl}

We derive the relation between CSD and reverse KL stated in \cref{sec:intro} and \cref{sec:background_training} in this section.
With both pair weights of CSD set to the detached student prediction, denoted CSD($S,S$), the CSD gradient is a constant multiple (\ie, twice) of the reverse-KL gradient for any detached target, including a target from a teacher whose parameters differ from those of the student.

\subsection{Notation}

Before the derivation, we restate the notation of the main manuscript for clarity.
Given an image--question pair $(I,x)$, the student $\pi_\theta$ generates a response $y=(y_1,\ldots,y_L)$, where $y_t$ denotes the token at position $t$.
At position $t$, the student prediction $\mathbf p_{\theta,t}^{S}=\pi_\theta(\cdot\mid I,x,y_{<t})$ is the distribution over the vocabulary $\mathcal V$ from which $y_t$ is sampled.
With the logits computed before the softmax newly denoted by $\mathbf z_{\theta,t}\in\mathbb R^{|\mathcal V|}$, the relation between $\mathbf z_{\theta,t}$ and $\mathbf p_{\theta,t}^{S}$ is as follows:
\begin{equation}
    \mathbf p_{\theta,t}^{S}=\operatorname{softmax}(\mathbf z_{\theta,t}).
    \label{eq:supp_softmax}
\end{equation}
Accordingly, the relation between the probability and the logits of each vocabulary candidate $v\in\mathcal V$ is as follows:
\begin{equation}
    [\mathbf p_{\theta,t}^{S}]_v
    =\frac{\exp([\mathbf z_{\theta,t}]_v)}{\sum_{u\in\mathcal V}\exp([\mathbf z_{\theta,t}]_u)}.
    \label{eq:supp_softmax_component}
\end{equation}

The target $\mathbf p_{\widetilde\theta,t}^{T}$ comes from a teacher with parameters $\widetilde\theta$, typically the current student parameters or their EMA (\cref{sec:background_opsd}), and receives no gradient.
Following \cref{eq:prelim_csd} and \cref{eq:method_csdsd_score}, the log ratio of the target to the student for each vocabulary candidate $v$ at position $t$ is then as follows:
\begin{equation}
    [\mathbf r_t]_v=\log[\mathbf p_{\widetilde\theta,t}^{T}]_v-\log[\mathbf p_{\theta,t}^{S}]_v.
    \label{eq:supp_log_ratio}
\end{equation}

\subsection{CSD with Student Pair Weights}
With the log ratio of \cref{eq:supp_log_ratio}, the CSD loss of \cref{eq:prelim_csd} at position $t$ is written as:
\begin{equation}
    \mathcal L_{\mathrm{CSD},t}(\theta)
    =\frac12\sum_{u,v\in\mathcal V}\omega_1(u)\,\omega_2(v)
    \bigl([\mathbf r_t]_u-[\mathbf r_t]_v\bigr)^2,
    \label{eq:supp_csd}
\end{equation}
where $\omega_1$ and $\omega_2$ are the pair weights over $\mathcal V$.

In CSD($S,S$)~\cite{kim2026csd}, both pair weights are set to the detached student prediction, $\omega_1=\omega_2=\operatorname{sg}(\mathbf p_{\theta,t}^{S})$, where $\operatorname{sg}(\cdot)$ denotes the stop-gradient operator.
Expanding the square gives the variance of the log ratio:
\begin{equation}
    \begin{aligned}
        &\mathcal L_{\mathrm{CSD},t}(\theta)\\
        &\quad=\frac12\sum_{u,v\in\mathcal V}
        [\operatorname{sg}(\mathbf p_{\theta,t}^{S})]_u[\operatorname{sg}(\mathbf p_{\theta,t}^{S})]_v
        \bigl([\mathbf r_t]_u-[\mathbf r_t]_v\bigr)^2\\
        &\quad=\mathbb E_{v\sim\operatorname{sg}(\mathbf p_{\theta,t}^{S})}\bigl[[\mathbf r_t]_v^2\bigr]
        -\bigl(\mathbb E_{v\sim\operatorname{sg}(\mathbf p_{\theta,t}^{S})}[\mathbf r_t]_v\bigr)^2\\
        &\quad=\operatorname{Var}_{v\sim\operatorname{sg}(\mathbf p_{\theta,t}^{S})}\bigl([\mathbf r_t]_v\bigr),
    \end{aligned}
    \label{eq:supp_csd_variance}
\end{equation}
where $\mathbb E_{v\sim\mathbf p}$ and $\operatorname{Var}_{v\sim\mathbf p}$ denote the mean and variance over candidates $v$ drawn from a distribution $\mathbf p$.
With the mean log ratio $\bar r_t=\mathbb E_{v\sim\operatorname{sg}(\mathbf p_{\theta,t}^{S})}[\mathbf r_t]_v$, the loss is also written as:
\begin{equation}
    \mathcal L_{\mathrm{CSD},t}(\theta)
    =\sum_{v\in\mathcal V}[\operatorname{sg}(\mathbf p_{\theta,t}^{S})]_v\bigl([\mathbf r_t]_v-\bar r_t\bigr)^2.
    \label{eq:supp_csd_centered}
\end{equation}

To obtain the gradient with respect to the student logits, we first differentiate the log ratio.
Since the target is detached, only the student term of \cref{eq:supp_log_ratio} depends on $\mathbf z_{\theta,t}$, and \cref{eq:supp_softmax_component} gives the derivative as follows:
\begin{equation}
    \frac{\partial[\mathbf r_t]_v}{\partial[\mathbf z_{\theta,t}]_k}
    =-\bigl(\mathbf 1_{\{v=k\}}-[\mathbf p_{\theta,t}^{S}]_k\bigr),
    \label{eq:supp_residual_gradient}
\end{equation}
where $\mathbf 1_{\{v=k\}}$ equals one if $v=k$ and zero otherwise.
Applying the chain rule to \cref{eq:supp_csd_centered} and substituting \cref{eq:supp_residual_gradient}, every term multiplied by $\sum_{v}[\operatorname{sg}(\mathbf p_{\theta,t}^{S})]_v([\mathbf r_t]_v-\bar r_t)=0$ vanishes, which leaves the logit gradient:
\begin{equation}
    \begin{aligned}
        &\frac{\partial\mathcal L_{\mathrm{CSD},t}(\theta)}{\partial[\mathbf z_{\theta,t}]_k}\\
        &\quad=2\sum_{v\in\mathcal V}[\operatorname{sg}(\mathbf p_{\theta,t}^{S})]_v\bigl([\mathbf r_t]_v-\bar r_t\bigr)
        \frac{\partial[\mathbf r_t]_v}{\partial[\mathbf z_{\theta,t}]_k}\\
        &\quad=-2\,[\operatorname{sg}(\mathbf p_{\theta,t}^{S})]_k\bigl([\mathbf r_t]_k-\bar r_t\bigr).
    \end{aligned}
    \label{eq:supp_csd_gradient}
\end{equation}

\subsection{Reverse KL and Relation to CSD($S,S$)}
Unlike CSD($S,S$), the reverse KL weights the log ratio by the trainable student prediction rather than by a detached copy.
With the log ratio of \cref{eq:supp_log_ratio}, the reverse KL between the student and the target is written as:
\begin{equation}
    \begin{aligned}
        &D_{\mathrm{KL}}\bigl(\mathbf p_{\theta,t}^{S}\,\|\,\mathbf p_{\widetilde\theta,t}^{T}\bigr)\\
        &\quad=\sum_{v\in\mathcal V}[\mathbf p_{\theta,t}^{S}]_v
        \log\frac{[\mathbf p_{\theta,t}^{S}]_v}{[\mathbf p_{\widetilde\theta,t}^{T}]_v}
        =-\mathbb E_{v\sim\mathbf p_{\theta,t}^{S}}[\mathbf r_t]_v.
    \end{aligned}
    \label{eq:supp_reverse_kl}
\end{equation}
Since both the weights $[\mathbf p_{\theta,t}^{S}]_v$ and the log ratio depend on $\mathbf z_{\theta,t}$, the gradient has two terms.
From \cref{eq:supp_softmax_component}, the softmax derivative is $\partial[\mathbf p_{\theta,t}^{S}]_v/\partial[\mathbf z_{\theta,t}]_k=[\mathbf p_{\theta,t}^{S}]_v(\mathbf 1_{\{v=k\}}-[\mathbf p_{\theta,t}^{S}]_k)$.
Substituting this derivative and \cref{eq:supp_residual_gradient}, the second term vanishes because $\sum_{v}[\mathbf p_{\theta,t}^{S}]_v(\mathbf 1_{\{v=k\}}-[\mathbf p_{\theta,t}^{S}]_k)=0$, which leaves the logit gradient:
\begin{equation}
    \begin{aligned}
        &\frac{\partial D_{\mathrm{KL}}(\mathbf p_{\theta,t}^{S}\|\mathbf p_{\widetilde\theta,t}^{T})}
        {\partial[\mathbf z_{\theta,t}]_k}\\
        &\quad=-\sum_{v\in\mathcal V}\frac{\partial[\mathbf p_{\theta,t}^{S}]_v}{\partial[\mathbf z_{\theta,t}]_k}[\mathbf r_t]_v
        -\sum_{v\in\mathcal V}[\mathbf p_{\theta,t}^{S}]_v\frac{\partial[\mathbf r_t]_v}{\partial[\mathbf z_{\theta,t}]_k}\\
        &\quad=-[\mathbf p_{\theta,t}^{S}]_k\bigl([\mathbf r_t]_k
        -\mathbb E_{v\sim\mathbf p_{\theta,t}^{S}}[\mathbf r_t]_v\bigr).
    \end{aligned}
    \label{eq:supp_reverse_kl_gradient}
\end{equation}

Since $\operatorname{sg}(\mathbf p_{\theta,t}^{S})$ has the same value as $\mathbf p_{\theta,t}^{S}$, the mean in \cref{eq:supp_reverse_kl_gradient} equals $\bar r_t$, and \cref{eq:supp_csd_gradient} is twice \cref{eq:supp_reverse_kl_gradient}.
Both objectives depend on $\theta$ only through $\mathbf z_{\theta,t}$, and the chain rule carries this relation to the parameter gradients:
\begin{equation}
    \nabla_\theta\bigl[\tfrac12\mathcal L_{\mathrm{CSD},t}(\theta)\bigr]
    =\nabla_\theta D_{\mathrm{KL}}\bigl(\mathbf p_{\theta,t}^{S}\,\|\,\mathbf p_{\widetilde\theta,t}^{T}\bigr).
    \label{eq:supp_local_gradient_identity}
\end{equation}
This relation holds at every $\theta$ and for any $\widetilde\theta$, since the pair weights of CSD($S,S$) always take the value of the current student and the target only needs to be detached.
\rev{With $\rho=0$, the loss $\ell_t$ of \cref{eq:method_csdsd_loss} equals $\tfrac12\mathcal L_{\mathrm{CSD},t}(\theta)$ of CSD($S,S$), so its factor $\tfrac14$ gives exactly the reverse-KL gradient.}

\section{Derivation of the \texorpdfstring{\csdsd{}}{C(SD)2} Weight}
\label{sec:supp_csdsd_weight}

In this section, we derive the first pair weight $\mathbf w_t$ and the coefficient $\kappa_t$ of \cref{eq:method_csdsd_weight}.
The derivation shows that $\mathbf w_t$ is the weight that counts the candidates with a large per-candidate loss the most while staying within the budget $b_t$ of the student prediction, and that the two terms of $\kappa_t$ come from this budget and from the nonnegativity of the weight.
We then derive the logit gradient of \csdsd{}, which adds a term proportional to $\kappa_t$ to the reverse-KL gradient of \cref{sec:supp_csd_reverse_kl}.

Following \cref{sec:method_third}, the pair weights are written with the self-teacher prediction under the original image, $\mathbf p_{\widetilde\theta,t}^{I}$, which receives no gradient.
Since the self-teacher shares the parameters of the student, $\mathbf p_{\widetilde\theta,t}^{I}$ has the same value as the detached student prediction $\operatorname{sg}(\mathbf p_{\theta,t}^{S})$ of \cref{sec:supp_csd_reverse_kl}, and we refer to it as the student prediction.
Throughout the derivation, $\mathbb E$, $\operatorname{Var}$, and $\operatorname{Cov}$ without a subscript are taken over candidates $v\sim\mathbf p_{\widetilde\theta,t}^{I}$, so the mean log ratio of \cref{eq:supp_csd_centered} is $\bar r_t=\mathbb E[\mathbf r_t]_v$.

\subsection{\rev{CSD vs. \texorpdfstring{\csdsd{}}{C(SD)2}}}
CSD was designed to transfer the logit-level information of a separate teacher, which differs from the student over many token candidates~\cite{kim2026csd}.
In self-distillation, the self-teacher is nearly the same model as the student and shares the response prefix, differing mainly in the input condition (\cref{sec:related_visual_opsd}).
The target therefore agrees with the student prediction on most candidates and departs from it only on the candidates affected by this difference in the input condition.
None of the pair weights used in CSD emphasizes these affected candidates: student weights give the reverse-KL gradient of \cref{eq:supp_local_gradient_identity}, teacher weights remain close to the student weights, and uniform weights give them the same weight as every other candidate.

\csdsd{} replaces the fixed first pair weight $\omega_1$ with a weight $\mathbf w_t$ that is recomputed at every position from the target (\cref{eq:method_csdsd_weight}).
Starting from the student prediction, $\mathbf w_t$ raises the weight of the affected candidates, whose per-candidate loss $m_t$ in \cref{eq:method_csdsd_score} is above average because the target departs from the student prediction on them, and lowers the weight of the remaining candidates.
The size of this shift is set by the budget $b_t$, which is $\rho\ge0$ times the KL divergence between the target and the student prediction.
A larger $\rho$ therefore yields a larger shift, and positions where the target equals the student prediction keep the student weights.
At $\rho=0$, $\mathbf w_t$ equals the student prediction, so \csdsd{} reduces to CSD($S,S$), and the factor $\tfrac14$ in \cref{eq:method_csdsd_loss} gives the reverse-KL gradient \rev{(\cref{sec:supp_csd_reverse_kl})}.

\subsection{Per-Candidate Form of the CSD Loss}
We first show why the CSD loss is a weighted sum of per-candidate losses, as stated in \cref{eq:method_csdsd_score}.
With the second pair weight $\omega_2=\mathbf p_{\widetilde\theta,t}^{I}$, the sum over $v$ in \cref{eq:supp_csd} for a fixed candidate $u$ expands around the mean log ratio $\bar r_t$ as:
\begin{equation}
    \begin{aligned}
        &\sum_{v\in\mathcal V}[\mathbf p_{\widetilde\theta,t}^{I}]_v\bigl([\mathbf r_t]_u-[\mathbf r_t]_v\bigr)^2\\
        &\quad=\bigl([\mathbf r_t]_u-\bar r_t\bigr)^2+\mathbb E\bigl[([\mathbf r_t]_v-\bar r_t)^2\bigr]
        =m_t(u)+\bar m_t,
    \end{aligned}
    \label{eq:supp_per_candidate_loss}
\end{equation}
where the cross term vanishes because $\mathbb E[[\mathbf r_t]_v-\bar r_t]=0$, $m_t(u)=([\mathbf r_t]_u-\bar r_t)^2$ is the per-candidate loss, and $\bar m_t=\mathbb E[m_t(v)]$ is the mean of the per-candidate loss.
Substituting \cref{eq:supp_per_candidate_loss} into \cref{eq:supp_csd} gives $\mathcal L_{\mathrm{CSD},t}=\tfrac12\sum_{v\in\mathcal V}\omega_1(v)(m_t(v)+\bar m_t)$, which is \cref{eq:method_csdsd_score}.
The first pair weight thus enters the loss linearly and only decides how much each per-candidate loss counts.
With the student weights $\omega_1=\mathbf p_{\widetilde\theta,t}^{I}$, each candidate counts by the student probability, and the loss equals $\bar m_t$, the variance of \cref{eq:supp_csd_variance}.

\subsection{Budgeted Weight Problem}
As noted in \cref{sec:method_third}, the per-candidate loss $m_t(v)$ is large for the candidates that the mask changes most.
To count these candidates more than the student weights do while staying close to the student prediction, we define the first pair weight as the solution of the following problem:
\begin{equation}
    \begin{aligned}
    &\max_{\mathbf w}\;\sum_{v\in\mathcal V}[\mathbf w]_v\,m_t(v)
    \quad\text{s.t.}\quad\sum_{v\in\mathcal V}[\mathbf w]_v=1,\\
    &\tfrac12\chi^2\bigl(\mathbf w\,\|\,\mathbf p_{\widetilde\theta,t}^{I}\bigr)
    =\frac12\sum_{v\in\mathcal V}\frac{\bigl([\mathbf w]_v-[\mathbf p_{\widetilde\theta,t}^{I}]_v\bigr)^2}{[\mathbf p_{\widetilde\theta,t}^{I}]_v}\le b_t,
    \end{aligned}
    \label{eq:supp_weight_problem}
\end{equation}
where the objective is the part of the CSD loss that depends on $\mathbf w$, and the budget $b_t=\rho\,D_{\mathrm{KL}}(\mathbf p_{\widetilde\theta,t}^{T}\|\mathbf p_{\widetilde\theta,t}^{I})$ of \cref{eq:method_csdsd_weight} bounds the divergence of $\mathbf w$ from the student prediction.
The divergence is the half chi-square divergence for two reasons.
First, it agrees with the KL divergence between $\mathbf w$ and the student prediction to second order, so the budget measures the departure of the weight on the same scale as the departure of the target, and $\rho$ sets the ratio between the two.
Second, it is quadratic in $\mathbf w$, so the problem has a closed-form solution and requires no search at each position.
The weight also needs to be nonnegative, and we impose this condition after solving \cref{eq:supp_weight_problem}.

\subsection{Closed-Form Solution}
To solve \cref{eq:supp_weight_problem}, we write $[\mathbf w]_v=[\mathbf p_{\widetilde\theta,t}^{I}]_v(1+\rev{h_v})$, where $\rev{h_v}$ is the relative change of the weight of candidate $v$, and the weights sum to one when $\mathbb E[\rev{h_v}]=0$.
With this change of variables, the objective and the budget constraint become:
\begin{equation}
    \begin{aligned}
        \sum_{v\in\mathcal V}[\mathbf w]_v\,m_t(v)&=\bar m_t+\operatorname{Cov}(\rev{h},m_t),\\
        \tfrac12\chi^2\bigl(\mathbf w\,\|\,\mathbf p_{\widetilde\theta,t}^{I}\bigr)&=\tfrac12\,\mathbb E[\rev{h_v^2}]\le b_t.
    \end{aligned}
    \label{eq:supp_weight_reparam}
\end{equation}
Only the covariance depends on $\rev{h}$, and the Cauchy--Schwarz inequality together with the budget constraint bounds it as:
\begin{equation}
    \operatorname{Cov}(\rev{h},m_t)
    \le\sqrt{\mathbb E[\rev{h_v^2}]\,\operatorname{Var}(m_t)}
    \le\sqrt{2b_t\operatorname{Var}(m_t)}.
    \label{eq:supp_weight_bound}
\end{equation}
Both inequalities hold with equality when $\rev{h}$ is proportional to the centered loss and uses the whole budget, $\rev{h_v}=\kappa\,(m_t(v)-\bar m_t)$ with $\kappa=\sqrt{2b_t/\operatorname{Var}(m_t)}$.
The solution of \cref{eq:supp_weight_problem} is therefore the affine tilt of \cref{eq:method_csdsd_weight}, which raises the weight of the candidates whose loss is above the mean and lowers the weight of the others.

A pair weight also needs to be nonnegative, which holds for the tilt when $\kappa\,(\bar m_t-m_t(v))\le1$ for every candidate $v$.
Since $m_t(v)\ge0$, the left side is at most $\kappa\,\bar m_t$, so $\kappa\le1/\bar m_t$ guarantees nonnegative weights without a search for the candidate with the smallest loss.
Taking the largest $\kappa$ that satisfies both conditions gives the coefficient of \cref{eq:method_csdsd_weight}:
\begin{equation}
    \kappa_t=\min\Bigl\{\sqrt{2b_t/\operatorname{Var}(m_t)},\;1/\bar m_t\Bigr\}.
    \label{eq:supp_kappa}
\end{equation}
When the first term is the smaller one, $\mathbf w_t$ solves \cref{eq:supp_weight_problem} and uses the whole budget.
Otherwise, $\mathbf w_t$ keeps the direction of the solution with a smaller tilt and uses only $\tfrac12\kappa_t^2\operatorname{Var}(m_t)$ of the budget.
In both cases, $b_t=0$ where the target equals the student prediction, so these positions keep the student weights, and $\rho=0$ recovers CSD($S,S$).

\subsection{Logit Gradient of \texorpdfstring{\csdsd{}}{C(SD)2}}
Finally, we derive the gradient of the loss $\ell_t$ of \cref{eq:method_csdsd_loss} with respect to the student logits $\mathbf z_{\theta,t}$.
Both pair weights are detached, so only the log ratios depend on the logits, and \cref{eq:supp_residual_gradient} gives $\partial([\mathbf r_t]_u-[\mathbf r_t]_v)/\partial[\mathbf z_{\theta,t}]_k=-(\mathbf 1_{\{u=k\}}-\mathbf 1_{\{v=k\}})$.
Applying the chain rule to \cref{eq:method_csdsd_loss} and collecting the terms with $u=k$ and $v=k$ gives:
\begin{equation}
    \begin{aligned}
        \frac{\partial\ell_t(\theta)}{\partial[\mathbf z_{\theta,t}]_k}
        =-\tfrac12\bigl(&[\mathbf w_t]_k([\mathbf r_t]_k-\bar r_t)\\
        &+[\mathbf p_{\widetilde\theta,t}^{I}]_k\bigl([\mathbf r_t]_k-\mathbb E_{v\sim\mathbf w_t}[\mathbf r_t]_v\bigr)\bigr).
    \end{aligned}
    \label{eq:supp_csdsd_gradient}
\end{equation}
Substituting the tilt $[\mathbf w_t]_k=[\mathbf p_{\widetilde\theta,t}^{I}]_k(1+\kappa_t(m_t(k)-\bar m_t))$, which also gives $\mathbb E_{v\sim\mathbf w_t}[\mathbf r_t]_v=\bar r_t+\kappa_t\operatorname{Cov}(\mathbf r_t,m_t)$, separates the gradient into two terms:
\begin{equation}
    \begin{aligned}
        \frac{\partial\ell_t(\theta)}{\partial[\mathbf z_{\theta,t}]_k}
        =&-[\mathbf p_{\widetilde\theta,t}^{I}]_k\bigl([\mathbf r_t]_k-\bar r_t\bigr)\\
        &-\tfrac{\kappa_t}{2}[\mathbf p_{\widetilde\theta,t}^{I}]_k\Bigl(\bigl([\mathbf r_t]_k-\bar r_t\bigr)\bigl(m_t(k)-\bar m_t\bigr)\\
        &\qquad\qquad\quad-\operatorname{Cov}(\mathbf r_t,m_t)\Bigr).
    \end{aligned}
    \label{eq:supp_csdsd_gradient_split}
\end{equation}
The first term is the reverse-KL gradient of \cref{eq:supp_reverse_kl_gradient}, since $\mathbf p_{\widetilde\theta,t}^{I}$ has the value of the student prediction, and this is why \cref{eq:method_csdsd_loss} uses the factor $\tfrac14$.
The second term is proportional to $\kappa_t$: it strengthens the update of the candidates whose loss is above the mean and weakens the update of the others, and the covariance keeps the gradient summing to zero.
At $\rho=0$, $\kappa_t=0$ and only the reverse-KL gradient remains.

\section{First-Order Analysis of Contrastive Targets under a KL Bound}
\label{sec:supp_budget}

\Cref{sec:motivation_budget} relates the contrast to the shift of the target, and we derive this relation here.
We show that, once the KL bound limits the strength $\alpha$, the target moves a fixed distance from the self-teacher prediction regardless of the size of the contrast, so only the direction of the contrast matters.
As a result, the full contrast $\mathbf d^{0}$ moves the target toward the candidates favored by the evidence term $\mathbf d(\tau)$ only $\operatorname{Corr}_{\mathbf p}(\mathbf d^{0},\mathbf d(\tau))$ times as far as $\mathbf d(\tau)$ does.

As in \cref{sec:motivation_budget}, we consider a single response position and write $\mathbf p=\mathbf p^{I}$ for the self-teacher prediction under the original image.
The subscript $\mathbf p$ in $\mathbb E_{\mathbf p}$, $\operatorname{Var}_{\mathbf p}$, $\operatorname{Std}_{\mathbf p}$, $\operatorname{Cov}_{\mathbf p}$, and $\operatorname{Corr}_{\mathbf p}$ indicates statistics over candidates $v\sim\mathbf p$.
For a contrast $\mathbf d$ and a strength $\alpha\ge0$, the contrastive target of \cref{eq:motivation_budget_target} is $\mathbf q_\alpha\propto\mathbf p\odot\exp(\alpha\mathbf d)$.

\subsection{Shift of the Target along a Score}
We first measure how far the target moves toward the candidates that a score favors.
For a score $\mathbf e\in\mathbb R^{|\mathcal V|}$ over the candidates, this shift is the increase of the expected score, $\mathbb E_{\mathbf q_\alpha}[\mathbf e]-\mathbb E_{\mathbf p}[\mathbf e]$, which is positive when the target moves probability to the candidates with a high score.
Since the normalizer of $\mathbf q_\alpha$ is $\mathbb E_{\mathbf p}[\exp(\alpha\mathbf d)]=1+\alpha\,\mathbb E_{\mathbf p}[\mathbf d]+O(\alpha^2)$, the target expands around $\alpha=0$ as:
\begin{equation}
    \mathbf q_\alpha=\mathbf p\odot\bigl(\mathbf 1+\alpha(\mathbf d-\mathbb E_{\mathbf p}[\mathbf d]\,\mathbf 1)\bigr)+O(\alpha^2).
    \label{eq:supp_budget_expansion}
\end{equation}
Averaging $\mathbf e$ under both sides of \cref{eq:supp_budget_expansion} gives the shift:
\begin{equation}
    \mathbb E_{\mathbf q_\alpha}[\mathbf e]-\mathbb E_{\mathbf p}[\mathbf e]
    =\alpha\operatorname{Cov}_{\mathbf p}(\mathbf d,\mathbf e)+O(\alpha^2).
    \label{eq:supp_budget_cov}
\end{equation}
The target thus moves along $\mathbf e$ in proportion to the strength $\alpha$ and to the covariance between the contrast and the score.

\subsection{Strength Allowed by the KL Bound}
The KL bound of \cref{eq:motivation_budget_target} limits the strength through the divergence of the target from $\mathbf p$.
Expanding this divergence around $\alpha=0$ in the same way gives:
\begin{equation}
    D_{\mathrm{KL}}(\mathbf q_\alpha\|\mathbf p)=\tfrac{\alpha^2}{2}\operatorname{Var}_{\mathbf p}(\mathbf d)+O(\alpha^3).
    \label{eq:supp_budget_kl}
\end{equation}
The divergence grows with $\alpha$, so the bound $D_{\mathrm{KL}}(\mathbf q_\alpha\|\mathbf p)\le\zeta$ holds up to a largest strength, which to leading order is:
\begin{equation}
    \alpha_\zeta=\frac{\sqrt{2\zeta}}{\operatorname{Std}_{\mathbf p}(\mathbf d)}.
    \label{eq:supp_budget_alpha}
\end{equation}
Training uses $\alpha=1$ where this strength satisfies the bound and the largest strength within the bound otherwise (\cref{sec:supp_impl_view}), and we call the bound active in the latter case.
Under an active bound, $\alpha\operatorname{Std}_{\mathbf p}(\mathbf d)=\sqrt{2\zeta}$ whatever the contrast is: a contrast with twice the standard deviation receives half the strength.
The bound therefore removes the advantage of a larger contrast, and only the direction of the contrast remains to decide the shift.

\subsection{Full Contrast versus Evidence Term}
Under an active bound, substituting $\alpha=\alpha_\zeta$ into \cref{eq:supp_budget_cov} and writing the covariance as the product of the two standard deviations and the correlation gives the shift:
\begin{equation}
    \mathbb E_{\mathbf q}[\mathbf e]-\mathbb E_{\mathbf p}[\mathbf e]
    \approx\sqrt{2\zeta}\,\operatorname{Std}_{\mathbf p}(\mathbf e)\,\operatorname{Corr}_{\mathbf p}(\mathbf d,\mathbf e).
    \label{eq:supp_budget_shift}
\end{equation}
With $\operatorname{Cov}_{\mathbf p}$ as an inner product, $\operatorname{Std}_{\mathbf p}$ is the length of a vector and $\operatorname{Corr}_{\mathbf p}$ is the cosine of the angle between two vectors.
The bound thus fixes the length of the step from $\mathbf p$ at $\sqrt{2\zeta}$, and projecting this step onto $\mathbf e$ gives the shift along $\mathbf e$.

In \cref{sec:motivation_budget}, the score is the evidence term, $\mathbf e=\mathbf d(\tau)$, and the contrast is either $\mathbf d(\tau)$ or the full contrast $\mathbf d^{0}=\mathbf d(\tau)+\mathbf c(\tau)$ of \cref{eq:motivation_decomposition}.
With $\mathbf d=\mathbf d(\tau)$, the correlation is one, and the shift $\sqrt{2\zeta}\operatorname{Std}_{\mathbf p}(\mathbf d(\tau))$ is the largest that the bound allows along the evidence term.
With $\mathbf d=\mathbf d^{0}$, the shift is $\operatorname{Corr}_{\mathbf p}(\mathbf d^{0},\mathbf d(\tau))$ times this value, the factor of \cref{sec:motivation_budget}.

To see where the rest of the step goes, we split the context term into a part along the evidence term and a part uncorrelated with the evidence term:
\begin{equation}
    \begin{aligned}
        \mathbf c(\tau)&=\rev{\mu}\,\mathbf d(\tau)+\mathbf c_\perp(\tau),\\
        \rev{\mu}&=\operatorname{Cov}_{\mathbf p}(\mathbf c(\tau),\mathbf d(\tau))/\operatorname{Var}_{\mathbf p}(\mathbf d(\tau)),
    \end{aligned}
    \label{eq:supp_budget_split}
\end{equation}
so that $\operatorname{Cov}_{\mathbf p}(\mathbf c_\perp(\tau),\mathbf d(\tau))=0$.
With $\mathbf d^{0}=(1+\rev{\mu})\,\mathbf d(\tau)+\mathbf c_\perp(\tau)$ and $1+\rev{\mu}>0$, the factor becomes:
\begin{equation}
    \begin{aligned}
        &\operatorname{Corr}_{\mathbf p}(\mathbf d^{0},\mathbf d(\tau))\\
        &\quad=\Bigl(1+\frac{\operatorname{Var}_{\mathbf p}(\mathbf c_\perp(\tau))}{(1+\rev{\mu})^2\operatorname{Var}_{\mathbf p}(\mathbf d(\tau))}\Bigr)^{-1/2}.
    \end{aligned}
    \label{eq:supp_budget_factor}
\end{equation}
The factor equals one only when $\mathbf c_\perp(\tau)$ has zero variance and decreases as this variance grows relative to the variance of the evidence term.
This is the leak of \cref{sec:motivation_budget}: the uncorrelated part of the context term takes up part of the bound without moving the target along the evidence term.

The analysis holds to first order in $\alpha$ and requires an active bound for both contrasts, that is, $\operatorname{Std}_{\mathbf p}(\mathbf d)\ge\sqrt{2\zeta}\approx0.45$ for $\alpha=1$ and $\zeta=0.1$.
Where the bound is inactive for both, the strength is one, the shift is $\operatorname{Cov}_{\mathbf p}(\mathbf d,\mathbf d(\tau))$, and the full contrast moves the target $1+\rev{\mu}$ times as far along the evidence term.
The analysis also ignores the reduced candidate support used in training (\cref{sec:supp_impl_view}).

\section{Implementation Details}
\label{sec:supp_implementation}
We first detail the training framework and optimization used for the experiments of \cref{sec:experimental_setup} (\cref{sec:supp_impl_training}).
Following the order of \cref{sec:method}, the remaining subsections then describe the mechanisms and hyperparameters of the response-guided negative reference view (\cref{sec:supp_impl_view}), the student-paced revelation (\cref{sec:supp_controller}), and the \csdsd{} objective (\cref{sec:supp_impl_csdsd}).
\begin{table*}[!t]
    \centering
    \caption{\textbf{Effect of the attention layers on Qwen3.5-2B.}
    Each row lists the three self-attention layers, indexed from one, whose attention maps the response-guided score averages, and Ours equals the Qwen3.5-2B row of \cref{tab:main_qwen35_4b}.
    Benchmarks, Avg., and marks follow \cref{tab:main_qwen35_4b}.}
    \label{tab:supp_ablation_layers}
    \small
    \setlength{\tabcolsep}{2pt}
    \renewcommand{\arraystretch}{1.05}
    \definecolor{suppLayersOurs}{RGB}{218,239,226}
    \newlength{\suppLayersWidth}
    \setlength{\suppLayersWidth}{\textwidth}
    \addtolength{\suppLayersWidth}{-24\tabcolsep}
    \addtolength{\suppLayersWidth}{-\arrayrulewidth}
    \arrayrulecolor{black}
    \newcolumntype{L}[1]{>{\centering\arraybackslash}m{#1}}
    \begin{NiceTabular}{
        >{\raggedright\arraybackslash}m{.165\suppLayersWidth}
        L{.05\suppLayersWidth}
        L{.1\suppLayersWidth}
        L{.055\suppLayersWidth}
        L{.055\suppLayersWidth}
        L{.093\suppLayersWidth}
        L{.093\suppLayersWidth}
        L{.065\suppLayersWidth}
        L{.068\suppLayersWidth}
        L{.088\suppLayersWidth}
        L{.1\suppLayersWidth}
        L{.06\suppLayersWidth}}
    \CodeBefore
        \rowcolor{suppLayersOurs}{4}
    \Body
        \toprule
        \Block[l]{2-1}{\textbf{Layers}}
        & \Block[C,v-center]{1-8}{\textbf{Perception}} & & & & & & &
        & \Block[C,v-center]{1-2}{\textbf{Reasoning}} & & \Block{2-1}{\textbf{Avg.}} \\
        \cmidrule(lr){2-9}\cmidrule(lr){10-11}
        & V$^*$ & ZoomBench & HR4K & HR8K & MME-RW-EN & MME-RW-CN
        & BLINK & MMStar & MathVista & MathVision & \\
        \cmidrule(r){1-1}\cmidrule(lr){2-9}\cmidrule(lr){10-11}\cmidrule(lr){12-12}
        4, 8, 12
        & \underline{85.86} & 47.10 & 79.00 & 77.13
        & \textbf{72.84} & \textbf{68.72} & 61.70 & \textbf{76.93}
        & 76.80 & \underline{42.37}
        & 68.85 \\
        12, 16, 20 (\textbf{Ours})
        & \textbf{87.96} & \underline{48.28} & \underline{79.75} & \textbf{78.88}
        & 72.46 & \underline{68.68} & \underline{61.86} & \underline{76.40}
        & \textbf{78.30} & \textbf{42.83}
        & \textbf{69.54} \\
        16, 20, 24
        & 83.77 & \textbf{49.11} & \textbf{81.63} & \underline{78.25}
        & \underline{72.60} & 68.40 & \textbf{62.13} & 75.53
        & \underline{78.10} & 41.18
        & \underline{69.07} \\
        \bottomrule
    \end{NiceTabular}
\end{table*}

\subsection{Training Setup}
\label{sec:supp_impl_training}
Training builds on verl~\cite{sheng2025hybridflow} with vLLM~\cite{kwon2023vllm} rollouts and FSDP with bfloat16 mixed precision, and thinking mode is disabled.
All models are trained on NVIDIA H100 and A100 GPUs.
Each update generates one response per prompt for 96 prompts with greedy decoding at temperature 1.0, with maximum prompt and response lengths of 8,192 and 1,024 tokens.
The student is optimized with AdamW under a cosine learning-rate schedule.

\subsection{Response-Guided Negative Reference View}
\label{sec:supp_impl_view}
\begin{table*}[!t]
    \centering
    \caption{\textbf{Effect of the response weights on Qwen3.5-2B.}
    Uniform replaces the weights $\beta_t$ of \cref{eq:method_response_weights} with $1/L$, and Ours equals the Qwen3.5-2B row of \cref{tab:main_qwen35_4b}.
    Benchmarks and Avg.\ follow \cref{tab:main_qwen35_4b}, and bold marks the higher score.}
    \label{tab:supp_ablation_weights}
    \small
    \setlength{\tabcolsep}{2pt}
    \renewcommand{\arraystretch}{1.05}
    \definecolor{suppWeightsOurs}{RGB}{218,239,226}
    \newlength{\suppWeightsWidth}
    \setlength{\suppWeightsWidth}{\textwidth}
    \addtolength{\suppWeightsWidth}{-24\tabcolsep}
    \addtolength{\suppWeightsWidth}{-\arrayrulewidth}
    \arrayrulecolor{black}
    \newcolumntype{Z}[1]{>{\centering\arraybackslash}m{#1}}
    \begin{NiceTabular}{
        >{\raggedright\arraybackslash}m{.165\suppWeightsWidth}
        Z{.05\suppWeightsWidth}
        Z{.1\suppWeightsWidth}
        Z{.055\suppWeightsWidth}
        Z{.055\suppWeightsWidth}
        Z{.093\suppWeightsWidth}
        Z{.093\suppWeightsWidth}
        Z{.065\suppWeightsWidth}
        Z{.068\suppWeightsWidth}
        Z{.088\suppWeightsWidth}
        Z{.1\suppWeightsWidth}
        Z{.06\suppWeightsWidth}}
    \CodeBefore
        \rowcolor{suppWeightsOurs}{4}
    \Body
        \toprule
        \Block[l]{2-1}{\textbf{Weights}}
        & \Block[C,v-center]{1-8}{\textbf{Perception}} & & & & & & &
        & \Block[C,v-center]{1-2}{\textbf{Reasoning}} & & \Block{2-1}{\textbf{Avg.}} \\
        \cmidrule(lr){2-9}\cmidrule(lr){10-11}
        & V$^*$ & ZoomBench & HR4K & HR8K & MME-RW-EN & MME-RW-CN
        & BLINK & MMStar & MathVista & MathVision & \\
        \cmidrule(r){1-1}\cmidrule(lr){2-9}\cmidrule(lr){10-11}\cmidrule(lr){12-12}
        Uniform ($1/L$)
        & 84.82 & \textbf{48.52} & 79.38 & 78.13
        & \textbf{72.63} & \textbf{68.77} & 61.65 & \textbf{77.00}
        & 77.20 & 41.97
        & 69.01 \\
        \textbf{Ours} ($\beta_t\propto g_t$)
        & \textbf{87.96} & 48.28 & \textbf{79.75} & \textbf{78.88}
        & 72.46 & 68.68 & \textbf{61.86} & 76.40
        & \textbf{78.30} & \textbf{42.83}
        & \textbf{69.54} \\
        \bottomrule
    \end{NiceTabular}
\end{table*}

\begin{table*}[!t]
    \centering
    \caption{\textbf{Effect of the visual curriculum on Qwen3-VL-4B over all ten benchmarks.}
    Conditions follow \cref{tab:schedule_controls}.
    Benchmarks, Avg., and marks follow \cref{tab:main_qwen35_4b}.}
    \label{tab:supp_ablation_curriculum}
    \small
    \setlength{\tabcolsep}{2pt}
    \renewcommand{\arraystretch}{1.05}
    \providecommand{\unmeasuredscore}{\textemdash}
    \providecommand{\pendingscore}{TBD}
    \definecolor{suppCurriculumOurs}{RGB}{218,239,226}
    \newlength{\suppCurriculumWidth}
    \setlength{\suppCurriculumWidth}{\textwidth}
    \addtolength{\suppCurriculumWidth}{-24\tabcolsep}
    \addtolength{\suppCurriculumWidth}{-\arrayrulewidth}
    \arrayrulecolor{black}
    \newcolumntype{D}[1]{>{\centering\arraybackslash}m{#1}}
    \begin{NiceTabular}{
        >{\raggedright\arraybackslash}m{.165\suppCurriculumWidth}
        D{.05\suppCurriculumWidth}
        D{.1\suppCurriculumWidth}
        D{.055\suppCurriculumWidth}
        D{.055\suppCurriculumWidth}
        D{.093\suppCurriculumWidth}
        D{.093\suppCurriculumWidth}
        D{.065\suppCurriculumWidth}
        D{.068\suppCurriculumWidth}
        D{.088\suppCurriculumWidth}
        D{.1\suppCurriculumWidth}
        D{.06\suppCurriculumWidth}}
    \CodeBefore
        \rowcolor{suppCurriculumOurs}{10}
    \Body
        \toprule
        \Block[l]{2-1}{\textbf{Condition}}
        & \Block[C,v-center]{1-8}{\textbf{Perception}} & & & & & & &
        & \Block[C,v-center]{1-2}{\textbf{Reasoning}} & & \Block{2-1}{\textbf{Avg.}} \\
        \cmidrule(lr){2-9}\cmidrule(lr){10-11}
        & V$^*$ & ZoomBench & HR4K & HR8K & MME-RW-EN & MME-RW-CN
        & BLINK & MMStar & MathVista & MathVision & \\
        \cmidrule(r){1-1}\cmidrule(lr){2-9}\cmidrule(lr){10-11}\cmidrule(lr){12-12}
        Fixed $\tau=1$
        & 80.63 & \underline{49.23} & 83.38 & 79.50
        & \textbf{66.83} & 66.67 & 65.97 & 76.40
        & \underline{76.70} & \textbf{52.24}
        & 69.76 \\
        Fixed $\tau=0.75$
        & 82.72 & 48.76 & \underline{84.50} & \textbf{81.88}
        & 66.53 & 66.77 & 66.23 & 76.40
        & 76.20 & 49.34
        & \underline{69.93} \\
        Fixed $\tau=0.5$
        & \underline{83.77} & 48.17 & 84.00 & \underline{81.25}
        & 66.56 & 66.47 & 66.02 & \textbf{77.27}
        & 74.90 & \underline{50.20}
        & 69.86 \\
        Fixed $\tau=0.25$
        & 83.25 & 48.05 & 84.13 & 80.00
        & 66.25 & 66.32 & \textbf{66.81} & 75.67
        & 75.20 & 48.88
        & 69.45 \\
        \midrule
        Random selection
        & 81.15 & \underline{49.23} & 83.75 & 77.88
        & 66.22 & 66.28 & 66.02 & 75.60
        & 76.40 & 46.78
        & 68.93 \\
        Linear
        & \underline{83.77} & 48.52 & 82.88 & 81.00
        & 66.66 & \textbf{66.88} & 66.12 & 75.80
        & 75.70 & 49.77
        & 69.71 \\
        Reverse linear
        & 82.72 & 48.40 & \textbf{85.00} & 79.88
        & 66.56 & 66.72 & \underline{66.28} & 76.27
        & 75.90 & 49.61
        & 69.73 \\
        \midrule
        \textbf{Ours} (feedback)
        & \textbf{84.29} & \textbf{49.35} & 83.38 & 80.50
        & \underline{66.73} & \underline{66.86} & 65.91 & \underline{76.60}
        & \textbf{76.80} & 49.84
        & \textbf{70.03} \\
        \bottomrule
    \end{NiceTabular}
\end{table*}

The response-guided score of \cref{eq:method_patch_scores} requires the self-attention maps of the student.
Since extracting these maps from every layer is computationally costly, we select, for each of the four backbones, three self-attention layers in the middle section of the decoder and average their maps.
\Cref{sec:supp_ablation_view} further explores this choice of layer.

Following prior work~\cite{vad2026}, the predictions are computed on the 100 most probable candidates under $\mathbf p_{\widetilde\theta,t}^{I}$ and one bin that pools the remaining vocabulary.
The contrast strength $\alpha$ of \cref{eq:method_target} is set to 1 in all experiments, and at positions where the target exceeds the KL bound $\zeta=0.1$, $\alpha$ is reduced to the largest value within the bound.

\subsection{Student-Paced Revelation}
\label{sec:supp_controller}
\begin{algorithm}[t]
\caption{Feedback control of the masking fraction}
\label{alg:visual_guidance}
\begin{algorithmic}[1]
    \Require level $\xi^\star$, tolerance $\delta$, gain $\gamma$, smoothing factor $\lambda$, maximum change $\rev{\psi_{\max}}$, floor $\tau_{\min}$
    \State $\tau \gets 1$, $\bar{\xi} \gets 1$
    \For{each update $s$ after the warm-up}
        \State $\bar{\xi} \gets \lambda\,\bar{\xi} + (1-\lambda)\operatorname{median}_{y}\,\xi_s(y)$
        \State $\rev{\psi} \gets \operatorname{clip}\bigl(\gamma\,(\xi^\star - \bar{\xi}),\,-\rev{\psi_{\max}},\,\rev{\psi_{\max}}\bigr)$
        \State \textbf{if} $|\xi^\star - \bar{\xi}| > \delta$ \textbf{then} $\tau \gets \operatorname{clip}(\tau + \rev{\psi},\,\tau_{\min},\,1)$
    \EndFor
\end{algorithmic}
\end{algorithm}
To help understand the controller of \cref{sec:method_second}, \cref{alg:visual_guidance} details the update of the masking fraction.
For training stability, $\tau$ stays at one during a warm-up of 26 updates.
As in \cref{sec:method_second}, $\tau$ changes only when the smoothed ratio $\bar\xi$ leaves the band $\xi^\star\pm\delta$, and the size of the change is proportional to the deviation from the level.
We set the hyperparameters that denote level, tolerance, \rev{gain, and smoothing factor} of \cref{alg:visual_guidance} to $\xi^\star=0.85$, $\delta=0.03$, \rev{$\gamma=0.25$, and $\lambda=0.8$}, respectively.
The maximum change per update and the floor are set to $\rev{\psi_{\max}}=0.025$ and $\tau_{\min}=0.325$, where $\operatorname{clip}(x,a,b)$ limits $x$ to $[a,b]$.

\subsection{\texorpdfstring{\csdsd{}}{C(SD)2}}
\label{sec:supp_impl_csdsd}
The budget $b_t$ of \cref{eq:method_csdsd_weight} limits how far the first pair weight $\mathbf w_t$ departs from the student prediction, and $\rho$ scales this budget.
We set $\rho=1$ for all four backbones, which lets $\mathbf w_t$ depart on the same scale as the target does (\cref{sec:supp_csdsd_weight}), and \cref{sec:supp_ablation_objective} further explores this choice.
Both pair weights are computed on the same candidates as the target (\cref{sec:supp_impl_view}).

\section{Further Ablation Studies}
\label{sec:supp_ablation_full}
To complement the ablation study of \cref{sec:experiments}, we provide further ablation studies of the three components of \cref{sec:method}, each evaluated on all ten benchmarks of \cref{tab:main_qwen35_4b}.
We first examine two design choices of the response-guided negative reference view that the main manuscript does not ablate, the attention layers (\cref{sec:supp_ablation_view}) and the response weights (\cref{sec:supp_ablation_weights}), on Qwen3.5-2B.
We then extend the ablations of the visual curriculum (\cref{sec:supp_ablation_curriculum}) and the training objective (\cref{sec:supp_ablation_objective}) in \cref{sec:experiments} to all ten benchmarks on Qwen3-VL-4B.
In all four studies, the design choices of the proposed framework match or exceed the alternatives that replace them.

\subsection{Effect of the Attention Layers for the Response-Guided Score}
\label{sec:supp_ablation_view}
Prior analyses of information flow show that LVLMs integrate question-relevant visual information into the text tokens mainly in the middle layers of the decoder, for both images~\cite{zhang2025crossmodalflow,kaduri2025whatsintheimage} and videos~\cite{kim2026maptheflow}.
Following these findings, the response-guided score of \cref{eq:method_patch_scores} reads the attention maps of three self-attention layers in the middle section of the decoder (\cref{sec:supp_impl_view}).
To further examine this choice, we consider Qwen3.5-2B, which provides self-attention maps at six of the 24 decoder layers and on which \ours{} uses layers 12, 16, and 20.
We train the same model with the three earliest layers (4, 8, and 12) or the three latest layers (16, 20, and 24), while keeping every other setting.
In \cref{tab:supp_ablation_layers}, the layers of ours reach the highest average (69.54), and the earlier and later layers lower it to 68.85 and 69.07, with the largest drop on V$^*$ in both cases.
This indicates that the middle layers, where the prior analyses locate the integration of visual and textual information, provide the most suitable attention maps for the response-guided score, which supports our design choice.

\subsection{Effect of the Response Weights}
\label{sec:supp_ablation_weights}
\begin{table*}[!t]
    \centering
    \caption{\textbf{Effect of the training objective and $\rho$ on Qwen3-VL-4B over all ten benchmarks.}
    Rows follow \cref{tab:loss_reweighting} and \cref{tab:ablation_rho}, where all rows share the visual curriculum and Ours is \csdsd{} with $\rho=1$.
    Benchmarks, Avg., and marks follow \cref{tab:main_qwen35_4b}.}
    \label{tab:supp_ablation_objective}
    \small
    \setlength{\tabcolsep}{2pt}
    \renewcommand{\arraystretch}{1.05}
    \providecommand{\unmeasuredscore}{\textemdash}
    \providecommand{\pendingscore}{TBD}
    \definecolor{suppObjectiveOurs}{RGB}{218,239,226}
    \newlength{\suppObjectiveWidth}
    \setlength{\suppObjectiveWidth}{\textwidth}
    \addtolength{\suppObjectiveWidth}{-24\tabcolsep}
    \addtolength{\suppObjectiveWidth}{-\arrayrulewidth}
    \arrayrulecolor{black}
    \newcolumntype{K}[1]{>{\centering\arraybackslash}m{#1}}
    \begin{NiceTabular}{
        >{\raggedright\arraybackslash}m{.165\suppObjectiveWidth}
        K{.05\suppObjectiveWidth}
        K{.1\suppObjectiveWidth}
        K{.055\suppObjectiveWidth}
        K{.055\suppObjectiveWidth}
        K{.093\suppObjectiveWidth}
        K{.093\suppObjectiveWidth}
        K{.065\suppObjectiveWidth}
        K{.068\suppObjectiveWidth}
        K{.088\suppObjectiveWidth}
        K{.1\suppObjectiveWidth}
        K{.06\suppObjectiveWidth}}
    \CodeBefore
        \rowcolor{suppObjectiveOurs}{7}
    \Body
        \toprule
        \Block[l]{2-1}{\textbf{Objective}}
        & \Block[C,v-center]{1-8}{\textbf{Perception}} & & & & & & &
        & \Block[C,v-center]{1-2}{\textbf{Reasoning}} & & \Block{2-1}{\textbf{Avg.}} \\
        \cmidrule(lr){2-9}\cmidrule(lr){10-11}
        & V$^*$ & ZoomBench & HR4K & HR8K & MME-RW-EN & MME-RW-CN
        & BLINK & MMStar & MathVista & MathVision & \\
        \cmidrule(r){1-1}\cmidrule(lr){2-9}\cmidrule(lr){10-11}\cmidrule(lr){12-12}
        Forward KL
        & \underline{83.25} & 48.17 & \underline{83.50} & 79.38
        & 66.44 & 66.54 & \textbf{66.33} & 75.13
        & 75.10 & 48.88
        & 69.27 \\
        Reverse KL
        & 82.72 & 48.17 & 83.38 & \underline{80.64}
        & \underline{66.61} & 66.74 & \underline{66.23} & 76.27
        & 75.40 & 49.64
        & 69.58 \\
        CSD($S,S$) ($\rho=0$)
        & \underline{83.25} & \underline{48.28} & 82.75 & 80.25
        & 66.49 & 66.64 & 66.07 & \textbf{77.87}
        & 75.60 & 49.05
        & 69.63 \\
        \csdsd{} ($\rho=0.5$)
        & \textbf{84.29} & \underline{48.28} & 83.25 & \textbf{81.75}
        & \underline{66.61} & \underline{66.96} & 66.02 & 76.33
        & \textbf{76.90} & \textbf{50.59}
        & \textbf{70.10} \\
        \textbf{Ours} ($\rho=1$)
        & \textbf{84.29} & \textbf{49.35} & 83.38 & 80.50
        & \textbf{66.73} & 66.86 & 65.91 & \underline{76.60}
        & \underline{76.80} & \underline{49.84}
        & \underline{70.03} \\
        \csdsd{} ($\rho=2$)
        & \rev{82.72} & \rev{48.05} & \rev{\textbf{83.63}} & \rev{80.50}
        & 66.58 & \textbf{67.04} & 65.70 & 76.47
        & \rev{76.60} & 49.57
        & 69.69 \\
        \bottomrule
    \end{NiceTabular}
\end{table*}

\begin{table*}[!t]
    \centering
    \caption{\textbf{Results of training on ViRL39K with Qwen3-VL-4B.}
    Benchmarks, Avg., and marks follow \cref{tab:main_qwen35_4b}, and Base is the backbone without post-training.}
    \label{tab:virl_qwen3vl_4b}
    \small
    \setlength{\tabcolsep}{2pt}
    \renewcommand{\arraystretch}{1.05}
    \definecolor{virlVLTableOurs}{RGB}{218,239,226}
    \newlength{\virlVLTableContentWidth}
    \setlength{\virlVLTableContentWidth}{\textwidth}
    \addtolength{\virlVLTableContentWidth}{-26\tabcolsep}
    \addtolength{\virlVLTableContentWidth}{-\arrayrulewidth}
    \arrayrulecolor{black}
    \newcolumntype{Q}[1]{>{\centering\arraybackslash}m{#1}}
    \begin{NiceTabular}{
        >{\raggedright\arraybackslash}m{.1\virlVLTableContentWidth}
        Q{.065\virlVLTableContentWidth}
        Q{.05\virlVLTableContentWidth}
        Q{.1\virlVLTableContentWidth}
        Q{.055\virlVLTableContentWidth}
        Q{.055\virlVLTableContentWidth}
        Q{.093\virlVLTableContentWidth}
        Q{.093\virlVLTableContentWidth}
        Q{.065\virlVLTableContentWidth}
        Q{.068\virlVLTableContentWidth}
        Q{.088\virlVLTableContentWidth}
        Q{.1\virlVLTableContentWidth}
        Q{.06\virlVLTableContentWidth}}
    \CodeBefore
        \rowcolor{virlVLTableOurs}{6}
    \Body
        \toprule
        \Block[l]{2-1}{\textbf{Method}} & \Block{2-1}{\textbf{Param.}}
        & \Block[C,v-center]{1-8}{\textbf{Perception}} & & & & & & &
        & \Block[C,v-center]{1-2}{\textbf{Reasoning}} & & \Block{2-1}{\textbf{Avg.}} \\
        \cmidrule(lr){3-10}\cmidrule(lr){11-12}
        & & V$^*$ & ZoomBench & HR4K & HR8K & MME-RW-EN & MME-RW-CN
        & BLINK & MMStar & MathVista & MathVision & \\
        \cmidrule(r){1-1}\cmidrule(lr){2-2}\cmidrule(lr){3-10}\cmidrule(lr){11-12}\cmidrule(lr){13-13}
        Base & 4B
        & 81.68 & 45.09 & 80.38 & 75.00
        & 63.31 & 63.11 & \underline{66.39} & 73.60
        & 71.90 & 42.07
        & 66.25 \\
        VCSD & 4B
        & \underline{82.20} & \textbf{46.27} & \underline{81.13} & \underline{77.88}
        & \underline{65.75} & \underline{65.29} & \textbf{66.91} & \underline{75.87}
        & \textbf{75.10} & \underline{45.16}
        & \underline{68.16} \\
        S$^2$VOPD & 4B
        & \textbf{82.72} & 45.68 & 79.25 & 70.88
        & 64.25 & 64.09 & 64.97 & 71.80
        & 70.30 & 39.28
        & 65.32 \\
        \textbf{Ours} & 4B
        & 80.63 & \underline{46.04} & \textbf{83.88} & \textbf{78.88}
        & \textbf{66.18} & \textbf{66.03} & 66.07 & \textbf{76.27}
        & \underline{72.90} & \textbf{45.36}
        & \textbf{68.22} \\
        \bottomrule
    \end{NiceTabular}
\end{table*}

The response-guided score of \cref{eq:method_patch_scores} weights the attention map of each response token by $\beta_t$, which follows the visual sensitivity $g_t$ measured with the fully masked image $I^0$ (\cref{eq:method_response_weights}).
To show the effectiveness of this weighting process, we train Qwen3.5-2B with uniform weights, $\beta_t=1/L$, so that the score becomes the plain average of the attention maps over the response, which is equivalent to removing the weighting.
In \cref{tab:supp_ablation_weights}, the uniform weights lower the average from 69.54 to 69.01, with the largest drops on V$^*$ (3.14 points) and on the reasoning benchmarks MathVista and MathVision (1.10 and 0.86 points).
This indicates that the weighting is effective: the response tokens predicted from the image provide a more reliable cue for the visual evidence than a plain average.

\subsection{Effect of the Visual Curriculum}
\label{sec:supp_ablation_curriculum}
In \cref{tab:schedule_controls} of the main manuscript, we ablate the visual curriculum on five benchmarks.
\cref{tab:supp_ablation_curriculum} extends this ablation to all ten benchmarks.
Fixed $\tau$ keeps the masking fraction constant over all updates without the controller, where $\tau=1$ masks the whole image.
Random selection applies the same fraction $\tau_s$ as ours at every update $s$, but masks visual tokens sampled uniformly at random instead of the tokens with the highest response-guided score.
Linear lowers the fraction linearly from one to the floor $\tau_{\min}$ without the warm-up, and Reverse linear raises it from $\tau_{\min}$ to one, where both rank the visual tokens by the response-guided score.

Comparing Random selection with Ours shows that the location of the masking matters: under the same fractions, random locations lower the average from 70.03 to 68.93.
Feedback control matches the best fixed fraction (70.03 vs.\ 69.93 at $\tau=0.75$) and exceeds both linear schedules (69.71 and 69.73) without searching $\tau$.
The best fixed fraction is found only after training one model per $\tau$, whereas the controller reaches a different pace on each backbone (\cref{sec:supp_controller_traj}).
This indicates that letting the student decide both where to mask and when to reveal, without a predefined schedule, remains robustly effective on the full set of ten benchmarks.

\subsection{Other Training Objectives and Effect of the Pair Weight in \texorpdfstring{\csdsd{}}{C(SD)2}}
\label{sec:supp_ablation_objective}
In \cref{tab:loss_reweighting} and \cref{tab:ablation_rho} of the main manuscript, we ablate the objective and the budget $\rho$ of \csdsd{} on five benchmarks.
\Cref{tab:supp_ablation_objective} extends these ablations to all ten benchmarks.
Compared with Forward KL, Reverse KL, and CSD($S,S$), \csdsd{} keeps the highest average (70.03 against 69.27, 69.58, and 69.63) and attains the best score on six of the ten benchmarks, including both reasoning benchmarks.
This indicates that the advantage of the student-defined pair weight holds on the full benchmark set.

Although \cref{sec:supp_csd_reverse_kl} shows that CSD($S,S$) and reverse KL yield the same gradient, the two rows of \cref{tab:supp_ablation_objective} differ slightly (69.63 and 69.58).
We confirm that this gap comes from a difference in the rollouts, caused by the numerical precision and sampling of the rollout engine, and not from the objective.
On the same 11,582 response positions saved during the reverse KL run, we confirm that the logit gradients of the two losses coincide up to floating-point precision.
The rollouts, however, differ between the two runs even under the same data, seed, and greedy decoding: 71 of the 96 responses already differ at the first update, where the two students are still identical.
Specifically, the rollout engine computes the logits in bfloat16, where the largest logits often tie, and the tied candidates are then drawn at random.
Therefore, a gap of this size is an unavoidable variation between two training runs with the same gradient.

For the budget, $\rho=0.5$ and $\rho=1$ give the two highest averages (70.10 and 70.03), whereas $\rho=2$ falls to 69.69, so \csdsd{} is insensitive to $\rho$ within $[0.5,1]$.
We use $\rho=1$ in all experiments, for which the budget of the weight equals the divergence of the target from the student prediction and requires no additional scale (\cref{sec:supp_csdsd_weight}).

\section{Results with a Different Training Dataset}
\label{sec:supp_robustness}
\label{sec:virl_comparison}
To examine whether the improvement extends beyond Vision-OPD6K, we train VCSD, S$^2$VOPD, and \ours{} on ViRL39K with Qwen3-VL-4B.
We use the 36,580 single-image samples of ViRL39K, since the negative reference view of \ours{} operates on one image per sample, and every method keeps the training setting of \cref{tab:main_qwen35_4b} with only the training data replaced.
\Cref{tab:virl_qwen3vl_4b} reports the results of the base model and the three methods on the ten benchmarks.

\ours{} attains the highest average (68.22) and the best score on six of the ten benchmarks, including the high-resolution benchmarks HR4K and HR8K and both MME-RW benchmarks.
VCSD follows with an average of 68.16, so the two methods perform on par on this corpus.
In contrast, S$^2$VOPD falls below the base model (65.32 against 66.25), with the largest drops on HR8K (4.12 points) and MathVision (2.79 points).

\section{Analysis of the Visual Curriculum}
\label{sec:supp_quantitative}
Beyond the benchmark scores, we analyze how the student-paced visual curriculum behaves during training and what it changes in the student.
We first show that the feedback controller adapts the masking pace to each student model (\cref{sec:supp_controller_traj}).
We then show that the trained student relies more strongly on the regions that the response attends to (\cref{sec:supp_masking}) and that the response attention moves toward the target region (\cref{sec:supp_attention}).

\subsection{Adaptation of the Masking Pace}
\label{sec:supp_controller_traj}
\begin{figure}[t]
    \centering
    \includegraphics[width=\linewidth]{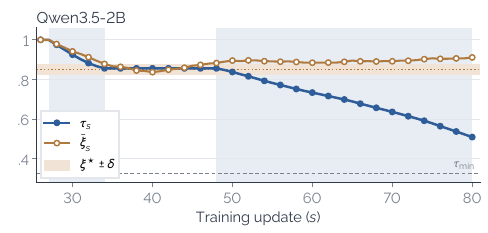}\\[2pt]
    \includegraphics[width=\linewidth]{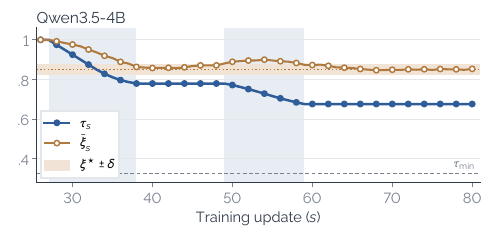}
    \caption{\textbf{Masking fraction under feedback control on the Qwen3.5 backbones.}
    As in \cref{fig:controller_trajectory}, $\tau_s$ decreases (blue shading) only while the smoothed ratio $\bar\xi_s$ is above the band $\xi^\star\pm\delta$ (brown).
    The dashed line marks the floor $\tau_{\min}$, the plots start at the end of the warm-up, and the Qwen3.5-4B panel repeats \cref{fig:controller_trajectory} with axis values.}
    \label{fig:supp_controller}
\end{figure}

The student-paced revelation of \cref{sec:method_second} lets the student set the pace of the revelation instead of a predefined schedule.
To show how this pace differs across students, \cref{fig:supp_controller} plots the masking fraction $\tau_s$ and the smoothed ratio $\bar\xi_s$ logged on the two Qwen3.5 backbones, which follow \cref{alg:visual_guidance} with the same controller values.
The controller holds $\tau_s$ while $\bar\xi_s$ stays inside the band: at 0.78 over updates 38--49 and at 0.68 from update 59 on Qwen3.5-4B, and at 0.86 over updates 34--48 on Qwen3.5-2B.
During the first hold, $\bar\xi_s$ rises (0.86 to 0.89 on Qwen3.5-4B, 0.84 to 0.88 on Qwen3.5-2B) as the evidence concentrates on the most-attended tokens, and $\tau_s$ then decreases again.
The two backbones thus end at $\tau_{80}=0.68$ and 0.51 under identical settings, and the Qwen3-VL backbones, on which the evidence is more concentrated, reach the floor $\tau_{\min}$ at update 67 (2B) and 73 (4B).
This indicates that the controller adapts the masking pace to each student, unlike a single predefined schedule.

\subsection{Reliance on the Attended Evidence}
\label{sec:supp_masking}
\Cref{sec:motivation_attention} shows on the base model that the regions with the highest response attention carry most of the visual evidence of the response.
To examine the effect of training, we repeat the masking analysis of \cref{fig:attention_localization:b} on the Qwen3-VL-4B students trained by VCSD, S$^2$VOPD, and \ours{}.
For each of the 191 V$^*$ questions, the base model generates one response with greedy decoding, and every model is evaluated on this response with teacher forcing.
Each model ranks the visual tokens by its own response-guided score (\cref{eq:method_patch_scores}), and we gray out the 10\% with the highest score, a random 10\%, or the 65\% with the lowest score.
We report the change of the next-token distribution relative to the change under the fully masked image $I^0$.

\begin{figure}[t]
    \centering
    \includegraphics[width=\linewidth]{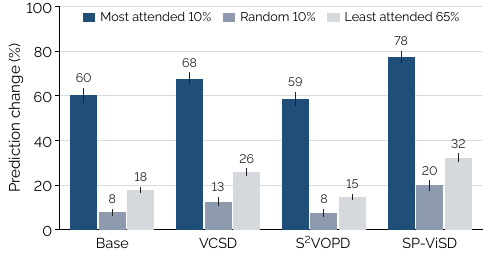}
    \caption{\textbf{Effect of masking after training (Qwen3-VL-4B, V$^*$).}
    Change of the next-token distribution when visual tokens are grayed out, relative to the fully masked image $I^0$, measured as in \cref{fig:attention_localization:b}.
    Error bars are 95\% bootstrap intervals over the 191 questions.}
    \label{fig:supp_masking_bars}
\end{figure}

In \cref{fig:supp_masking_bars}, masking the most-attended 10\% reproduces 78\% of the effect of full masking for the student trained by \ours{}, against 60\% for the base model, 68\% for VCSD, and 59\% for S$^2$VOPD.
For every model, this mask has a far larger effect than a random 10\% or the least-attended 65\%.
This indicates that \ours{} strengthens the reliance of the student on the visual evidence that the response attends to, more than the other visual OPSD methods do.
\Cref{fig:supp_masking_examples} and \cref{fig:supp_masking_examples_q35} show examples on the base Qwen3-VL-4B and Qwen3.5-4B, in which only masking the most-attended 10\% changes the answer.

\begin{figure}[t]
    \centering
    \includegraphics[width=\linewidth]{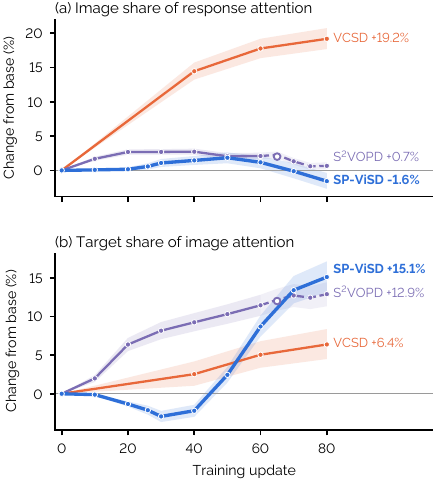}
    \caption{\textbf{Attention allocation during training (Qwen3.5-4B, 845 ZoomBench questions).}
    (a) Share of the response attention that reaches the image, and (b) share of the image attention inside the target region, each relative to the base model with 95\% bootstrap intervals over questions.}
    \label{fig:supp_attention_trajectory}
\end{figure}
\subsection{Attention Shift toward the Target}
\label{sec:supp_attention}
We next examine where the response attention of the student goes during training, on Qwen3.5-4B and ZoomBench.
For each question, one response is taken in a fixed hashed order from the answers of the three trained models, and every model, including the base model, is evaluated on this response with teacher forcing, so the models differ only in their attention.
As in the response-guided score (\cref{eq:method_patch_scores}), we weight the attention from each response position to the visual tokens by $\beta_t$ (\cref{eq:method_response_weights}) and average it over the heads of layers 12, 16, and 20.
Two quantities summarize each question: the image share, the fraction of this response attention that reaches the image, and the target share, the fraction of the image attention that falls inside the annotated target region.
We report each model relative to the base model, as the ratio of the mean image share and as the geometric mean of the per-question ratios of the target share, with 95\% bootstrap intervals over questions.

\Cref{fig:supp_attention_trajectory}a shows that VCSD raises the image share by 19.2\% at update 80 and S$^2$VOPD by 0.7\%, whereas \ours{} lowers it by 1.6\%.
The target share in \cref{fig:supp_attention_trajectory}b rises by 15.1\% for \ours{}, by 12.9\% for S$^2$VOPD, and by 6.4\% for VCSD.
Per question, the target share of \ours{} exceeds the target share of S$^2$VOPD by 2.0\% (0.3--3.8\%) and of VCSD by 8.2\% (6.7--9.7\%).
This indicates that \ours{} concentrates the response attention on the target region without increasing the attention to the image, whereas VCSD increases the attention to the image without concentrating it on the target.
\Cref{fig:supp_attention_maps} shows the response attention of the three trained models at update 80 on three ZoomBench questions, labeled with the target share.

\section{\rev{Limitations}}
\label{sec:supp_limitations}
Our experiments cover single-image questions and two model families at up to 4B parameters; larger models, other model families, and video or multi-image inputs are left for future work.
The negative reference view relies on the response attention of the student as a proxy for the visual evidence, so the benefit of the view depends on how well this attention localizes the evidence, and it is largest when the evidence occupies a small part of the image, as in Vision-OPD6K (\cref{sec:supp_robustness}).
Training also requires two additional forward passes of the self-teacher for each response, under the negative reference view and under the fully masked image, whereas inference is unchanged.

\begin{figure*}[p]
    \centering
    \includegraphics[width=\linewidth,height=0.93\textheight,keepaspectratio]{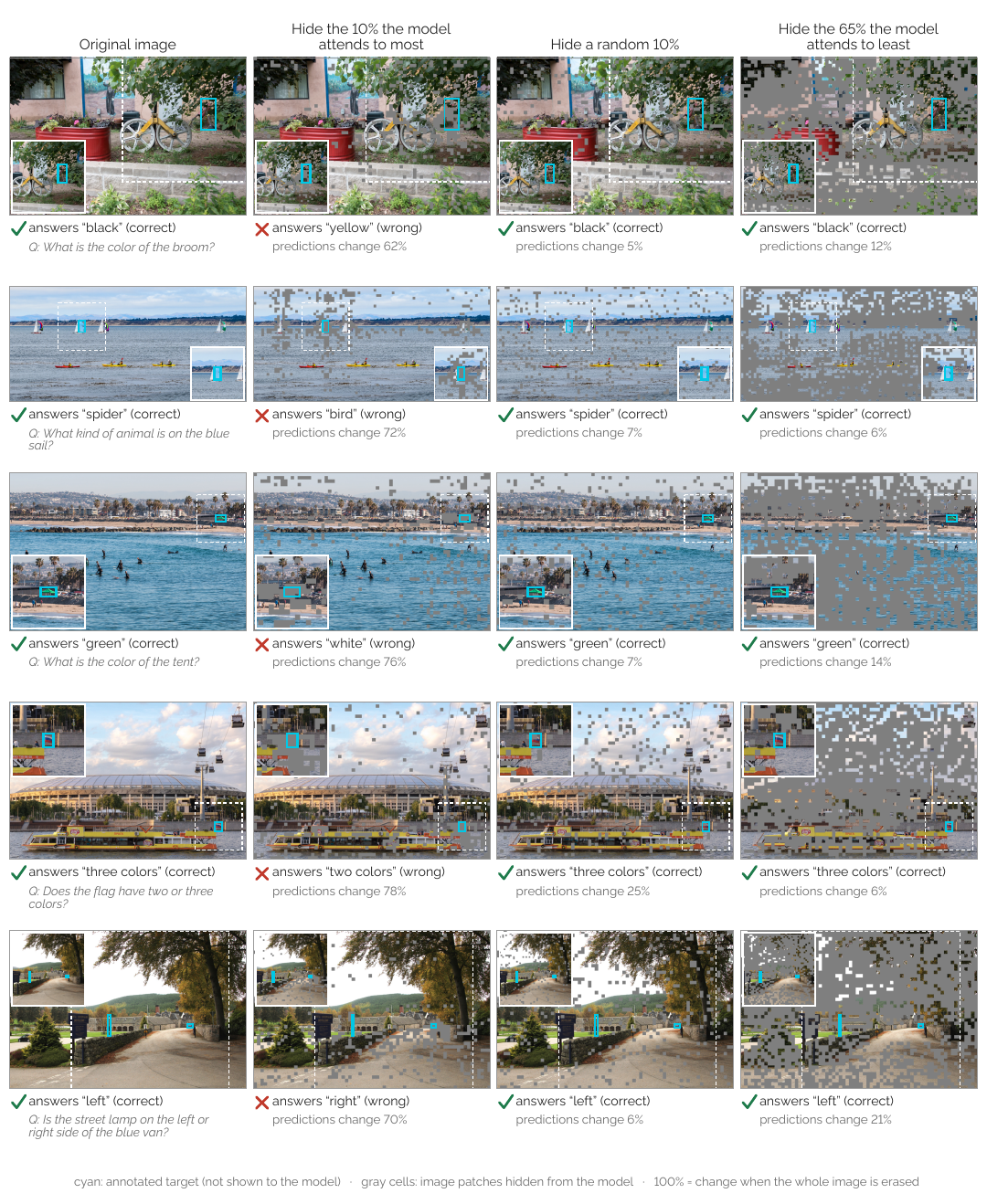}
    \caption{\textbf{Answers of the base Qwen3-VL-4B under each masked view.}
    Five V$^*$ questions, selected for a large masking effect, with the annotated target in the cyan box, which is never shown to the model.
    Masking the most-attended 10\% of the visual tokens changes the answer, whereas masking a random 10\% or the least-attended 65\% keeps it.}
    \label{fig:supp_masking_examples}
\end{figure*}
\begin{figure*}[p]
    \centering
    \includegraphics[width=\linewidth,height=0.93\textheight,keepaspectratio]{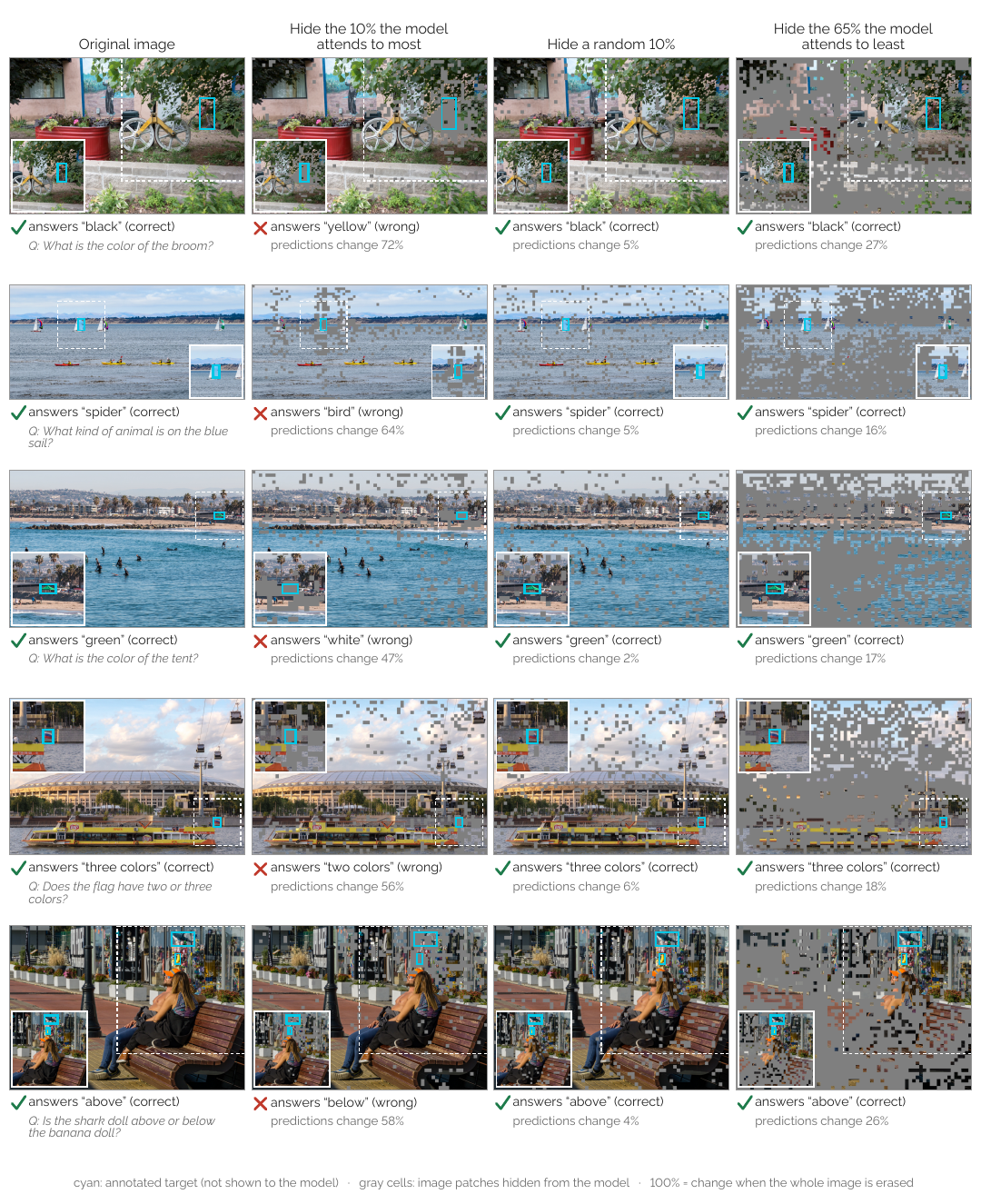}
    \caption{\textbf{Answers of the base Qwen3.5-4B under each masked view.}
    The first four questions also appear in \cref{fig:supp_masking_examples}, the visual tokens are ranked by the response attention of Qwen3.5-4B, and the notation follows \cref{fig:supp_masking_examples}.}
    \label{fig:supp_masking_examples_q35}
\end{figure*}

\clearpage
\twocolumn[{%
    \centering
    \includegraphics[width=\linewidth]{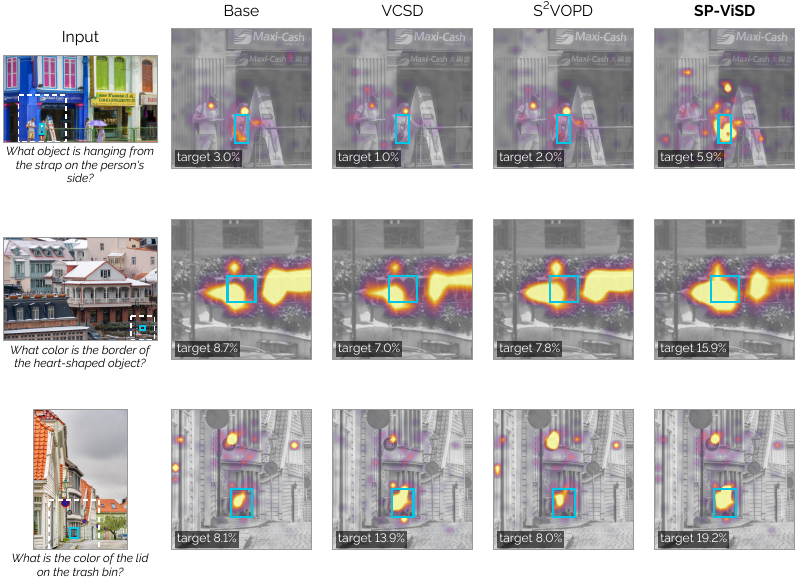}
    \captionsetup{type=figure}
    \captionof{figure}{\textbf{Response attention over the image at update 80 on three ZoomBench questions.}
    Each map is normalized over the image and shown inside the dashed window of the input, the cyan box is the annotated target, which is never shown to the model, and each label gives the target share.
    The three questions are selected among the 330 of 845 on which \ours{} has the highest target share of the three trained models.}
    \label{fig:supp_attention_maps}
    \vspace{1.2em}
}]
\raggedbottom
{
    \small
    \renewcommand{\refname}{Appendix References}
    
}

\fi

\end{document}